\documentclass[10pt,letterpaper,twocolumn,teaser,logo]{planarxiv}
\usepackage{xspace,adjustbox,wrapfig}

\DeclareMathSizes{8.5}{8.5}{6}{5}
\DeclareCaptionFont{volttable}{\fontsize{8.5}{10.5}\selectfont}
\newcommand{\VOLTTableStyle}{%
  \fontsize{8.5}{10.5}\selectfont
  \setlength{\tabcolsep}{3pt}%
  \renewcommand{\arraystretch}{1.10}%
  \setlength{\heavyrulewidth}{0.6pt}%
  \setlength{\lightrulewidth}{0.35pt}%
  \setlength{\aboverulesep}{2pt}%
  \setlength{\belowrulesep}{2pt}%
}
\newcommand{\modelname}{\textbf{VOLT}\xspace}
\newcommand{\modelnamenb}{VOLT\xspace}
\newcommand{\eg}{\textit{e.g.}\xspace}
\newcommand{\ie}{\textit{i.e.}\xspace}
\definecolor{LGray}{gray}{0.9}

\definecolor{AnchorColor}{HTML}{D31ED8}
\definecolor{PositiveColor}{HTML}{21D621}
\definecolor{NegativeColor}{HTML}{D62121}

\DeclareUnicodeCharacter{2191}{\ensuremath{\uparrow}}
\DeclareUnicodeCharacter{2193}{\ensuremath{\downarrow}}
\DeclareUnicodeCharacter{2192}{\ensuremath{\rightarrow}}

\newcommand{\voltheaderlogo}[2][]{%
  \raisebox{-.5\height}{\includegraphics[#1,height=32pt]{assets/logos/#2}}%
}
\headerlogos{%
  \makebox[\linewidth][s]{%
    \rule[-19pt]{0pt}{38pt}%
    \voltheaderlogo[trim=9bp 11bp 13bp 11bp,clip]{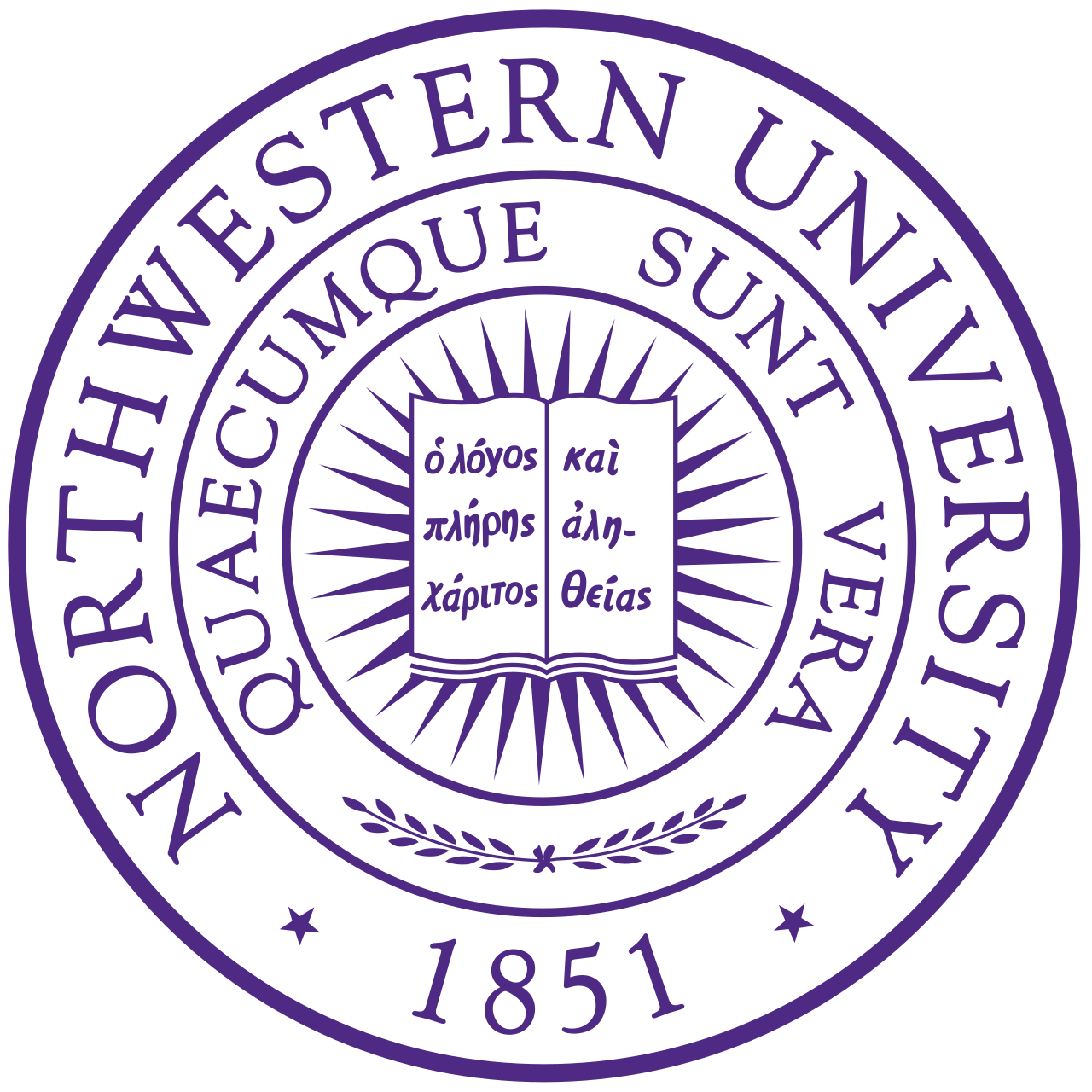}\hspace{5pt}%
    \voltheaderlogo[trim=29bp 0bp 67bp 2bp,clip]{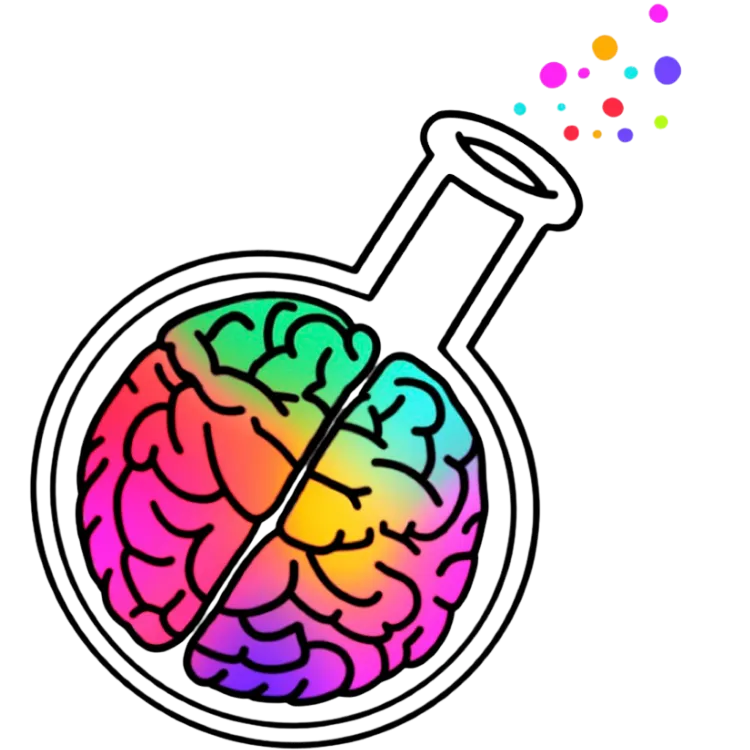}%
    \hspace{6pt}%
    \raisebox{\dimexpr(\depth-\height)/2\relax}{\sffamily\bfseries\footnotesize
      \textcolor{PlanAccent}{\shortstack[l]{Machine and Hybrid\\Intelligence Lab}}}\hfill
    \scalebox{0.75}{\voltheaderlogo{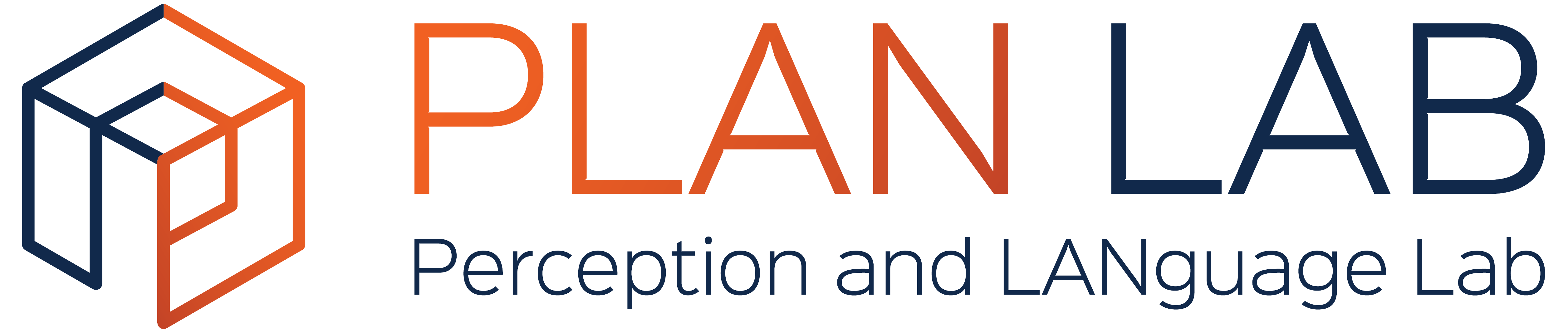}}\hspace{6pt}%
    \voltheaderlogo{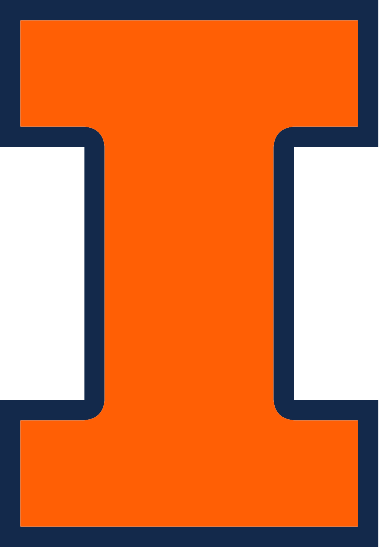}%
  }%
}

\title{VOLT: 3D Medical Foundation Model for\\
\underline{Vo}lumetric \underline{L}atent \underline{T}okenization}
\runningtitle{VOLT: Volumetric Latent Tokenization}

\newcommand{\affmark}[1]{\textsuperscript{\textcolor{PlanAccent}{#1}}}
\authorblock{\normalfont\fontsize{10}{13}\selectfont
  Gayatri Deshmukh\affmark{1,*}\quad
  Onkar Susladkar\affmark{1,*}\quad
  Kiet A. Nguyen\affmark{1}\quad
  Muntasir Wahed\affmark{1}\\[3pt]
  Halil Ertugrul Aktas\affmark{2}\quad
  Gorkem Durak\affmark{2}\quad
  Ismini Lourentzou\affmark{1,\textdagger}\quad
  Ulas Bagci\affmark{2,\textdagger}\\[5pt]
  {\fontsize{9}{11}\selectfont
  \textsuperscript{1}University of Illinois Urbana-Champaign\quad
  \textsuperscript{2}Northwestern University}
}
\authornote{\textsuperscript{*}Co-first authors\quad
\textsuperscript{\textdagger}Corresponding authors}
\hypersetup{pdfauthor={Gayatri Deshmukh, Onkar Susladkar, Kiet A. Nguyen, Muntasir Wahed, Halil Ertugrul Aktas, Gorkem Durak, Ismini Lourentzou, Ulas Bagci}}
\projecturl{https://bagcilab.com/volt/}
\paperlinks{\projectlinks}

\teaserposition{afterabstract}
\teaser{%
  \includegraphics[width=\linewidth]{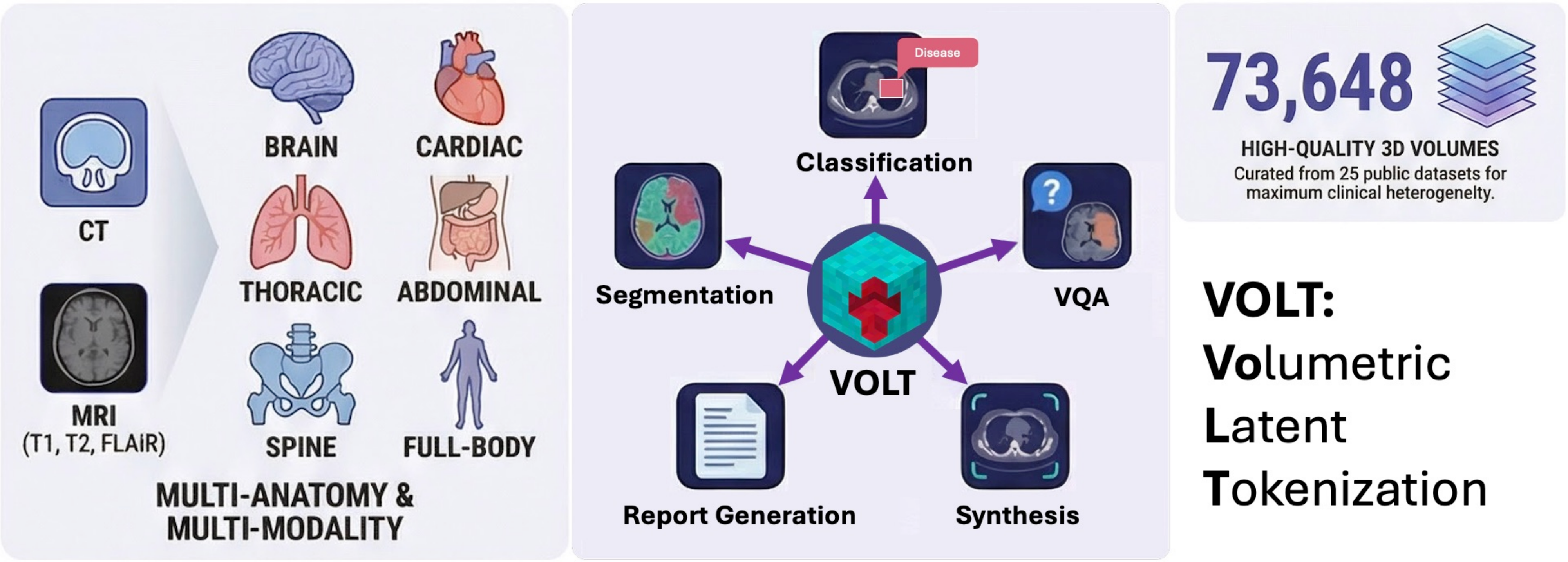}
  \caption{\textbf{VOLT overview.} Pretraining on 73,648 high-quality CT and MRI volumes spanning multiple anatomical regions yields a unified discrete volumetric representation. The frozen representation transfers to segmentation, classification, visual question answering, report generation, and synthesis.}
  \label{fig:teaser}
}

\newcommand{\MethodologyStageOne}{
\begin{figure*}[t]
    \centering
    \includegraphics[width=\linewidth]{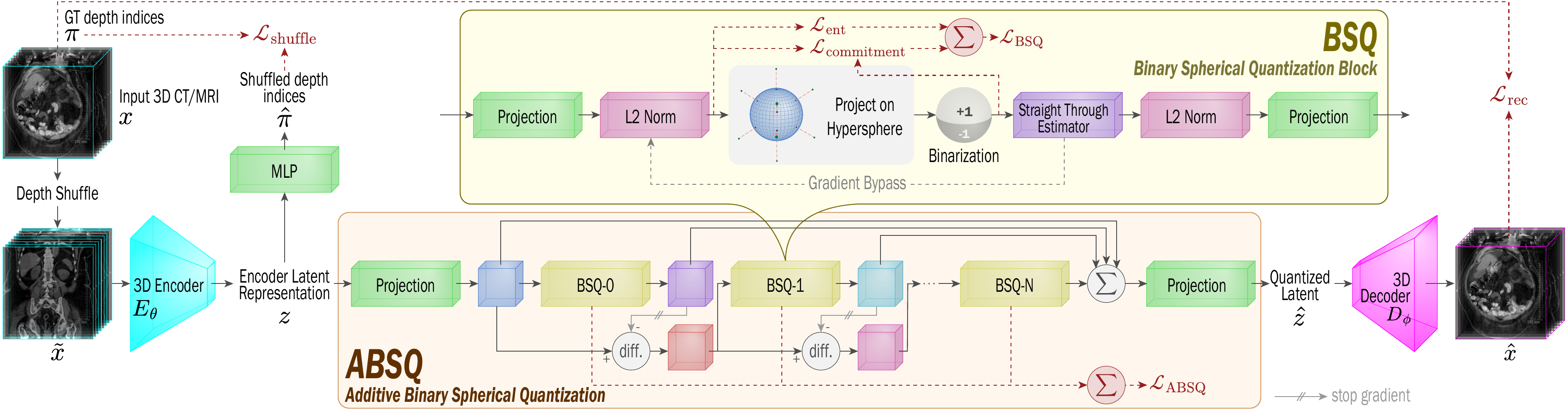}
    \caption{\textbf{Stage-1 \modelname{} training.} 3D volume $x$ undergoes Depth Shuffle and is encoded by 3D encoder $E_{\theta}$. The latent $z$ is discretized via the proposed ABSQ module $Q_{\Delta}$, composed of residual BSQ blocks, and decoded by $D_{\phi}$ to reconstruct $\hat{x}$. Training jointly optimizes $\mathcal{L}_{\mathrm{rec}}$ for anatomical reconstruction, $\mathcal{L}_{\mathrm{shuffle}}$ for depth-order reasoning, and $\mathcal{L}_{\mathrm{ABSQ}}$ for stable discrete quantization.}
    \label{fig:MethodologyStageOne}
\end{figure*}
}

\newcommand{\MethodologyStageTwo}{
  \begin{figure}[tbp]
    \centering
    \includegraphics[width=\linewidth]{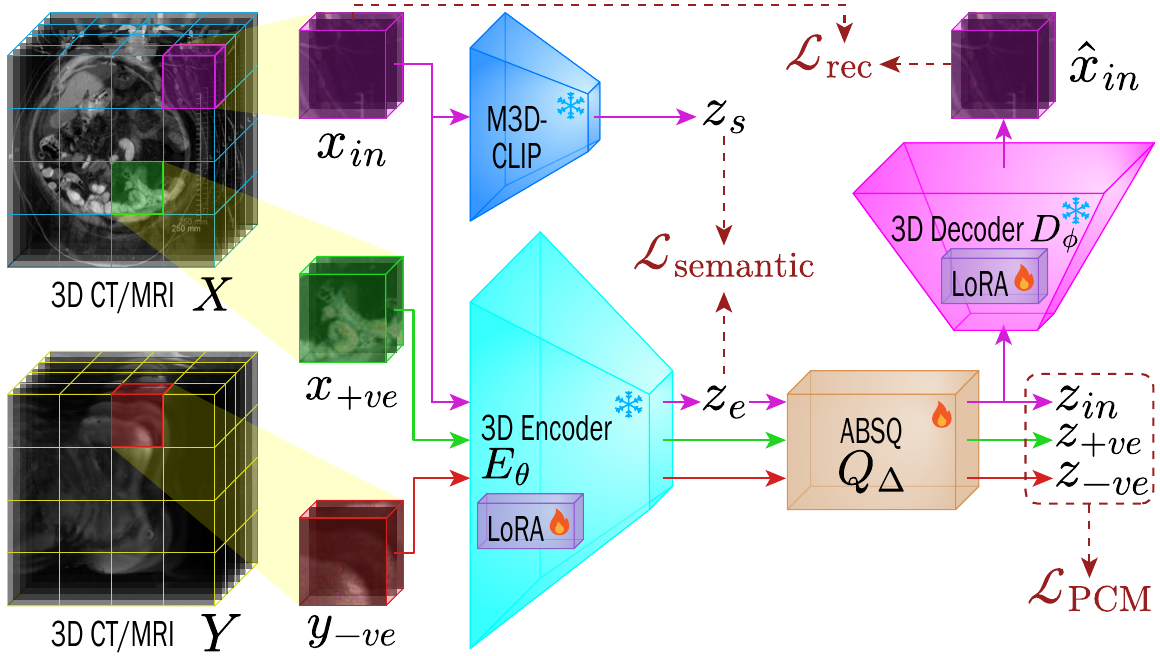}
    \caption{
    \textbf{Stage-2 training.} Initializing from Stage-1, \textcolor{AnchorColor}{anchor}, \textcolor{PositiveColor}{positive}, and \textcolor{NegativeColor}{negative} patches are quantized and optimized via $\mathcal{L}_{\mathrm{rec}}$ (anatomical fidelity), $\mathcal{L}_{\mathrm{PCM}}$ (volume consistency), and $\mathcal{L}_{\mathrm{semantic}}$ (frozen M3D-CLIP distillation) to yield scan-consistent semantic representations.}

    \label{fig:MethodologyStageTwo}

  \end{figure}
}

\newcommand{\SegmentationMainPaper}{
\begin{figure*}[t!]
    \centering
    \includegraphics[width=0.9\linewidth]{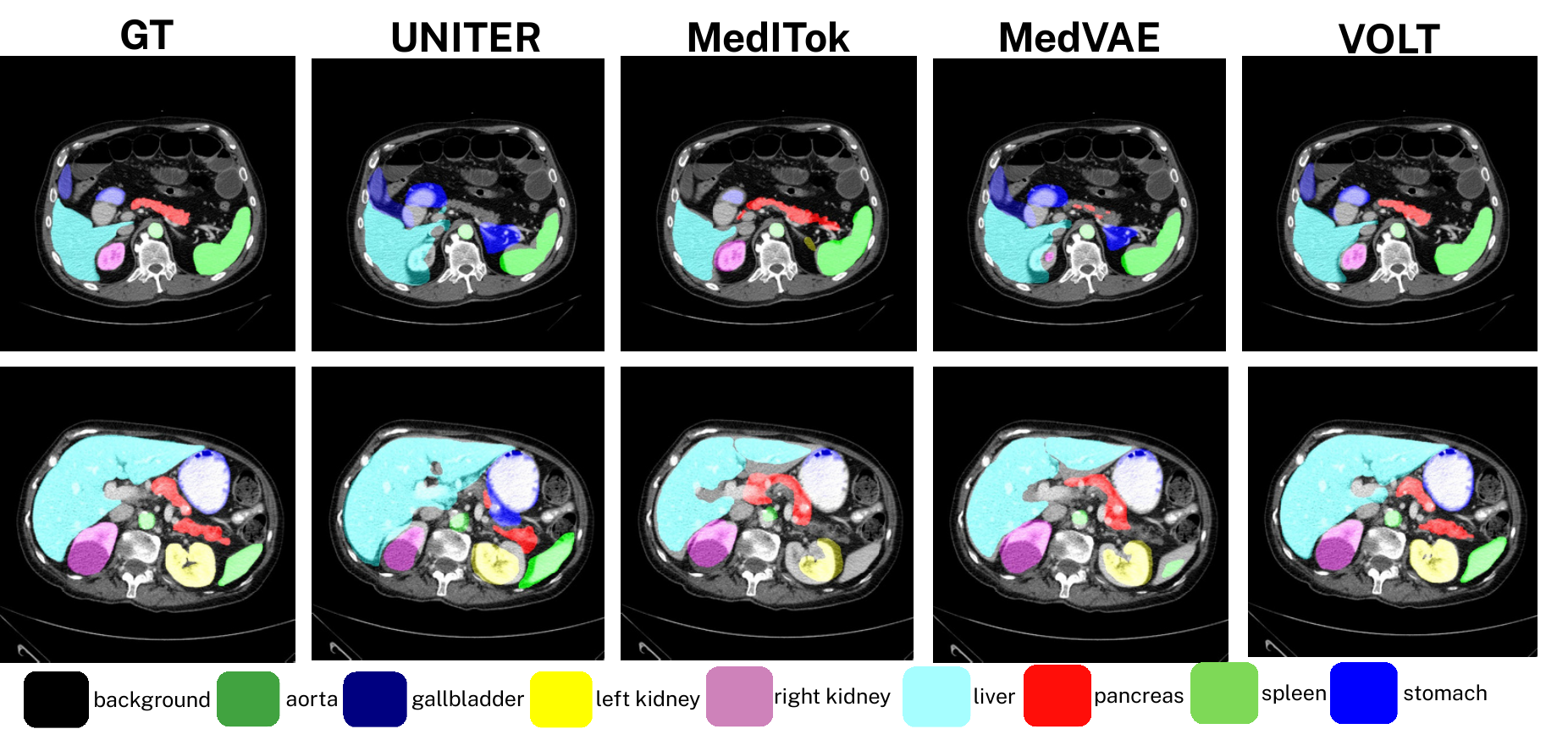}
    \caption{\textbf{Visual comparison of 3D segmentation results.} \modelname{} produces more complete regions and anatomically coherent boundaries with fewer spurious artifacts.}
    \label{fig:SegmentationMainPaper}
\end{figure*}
}

\newcommand{\SyntheticDataMainPaper}{%
\begin{figure*}[t]
    \centering
    \setlength{\abovecaptionskip}{3pt}
    \setlength{\belowcaptionskip}{0pt}

    \includegraphics[width=0.92\linewidth]
    {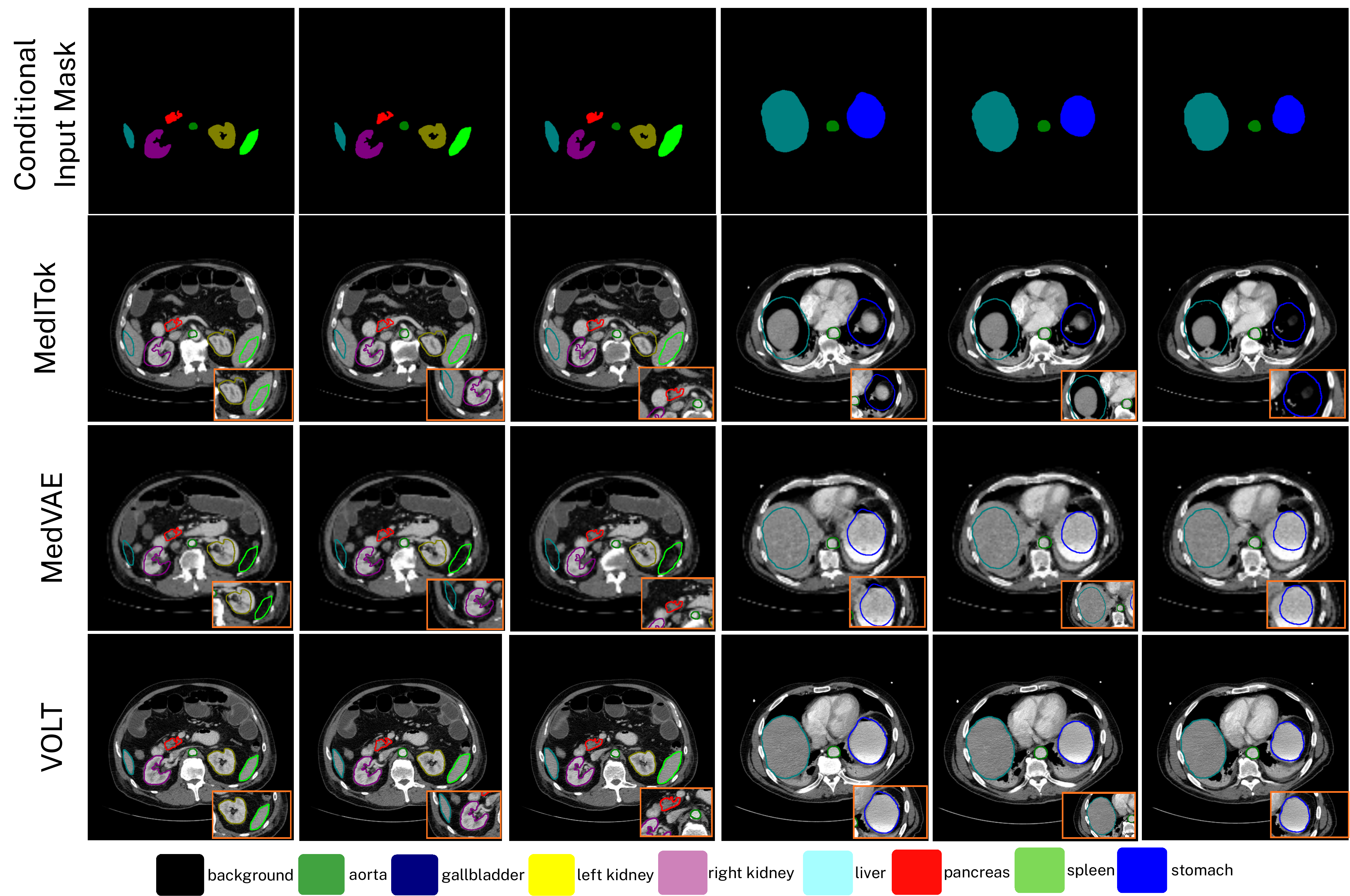}

    \caption{\textbf{Controllable 3D synthetic data generation.} Given input masks, \modelname{} better preserves mask boundaries, organ interfaces, and background consistency than prior methods.}
    \label{fig:SyntheticDataMainPaper}
\end{figure*}%
}

\newcommand{\ReconstructionMainPaper}{%
\begin{figure*}[t]
    \centering
    \setlength{\abovecaptionskip}{3pt}
    \setlength{\belowcaptionskip}{0pt}

    \includegraphics[width=0.92\linewidth]
    {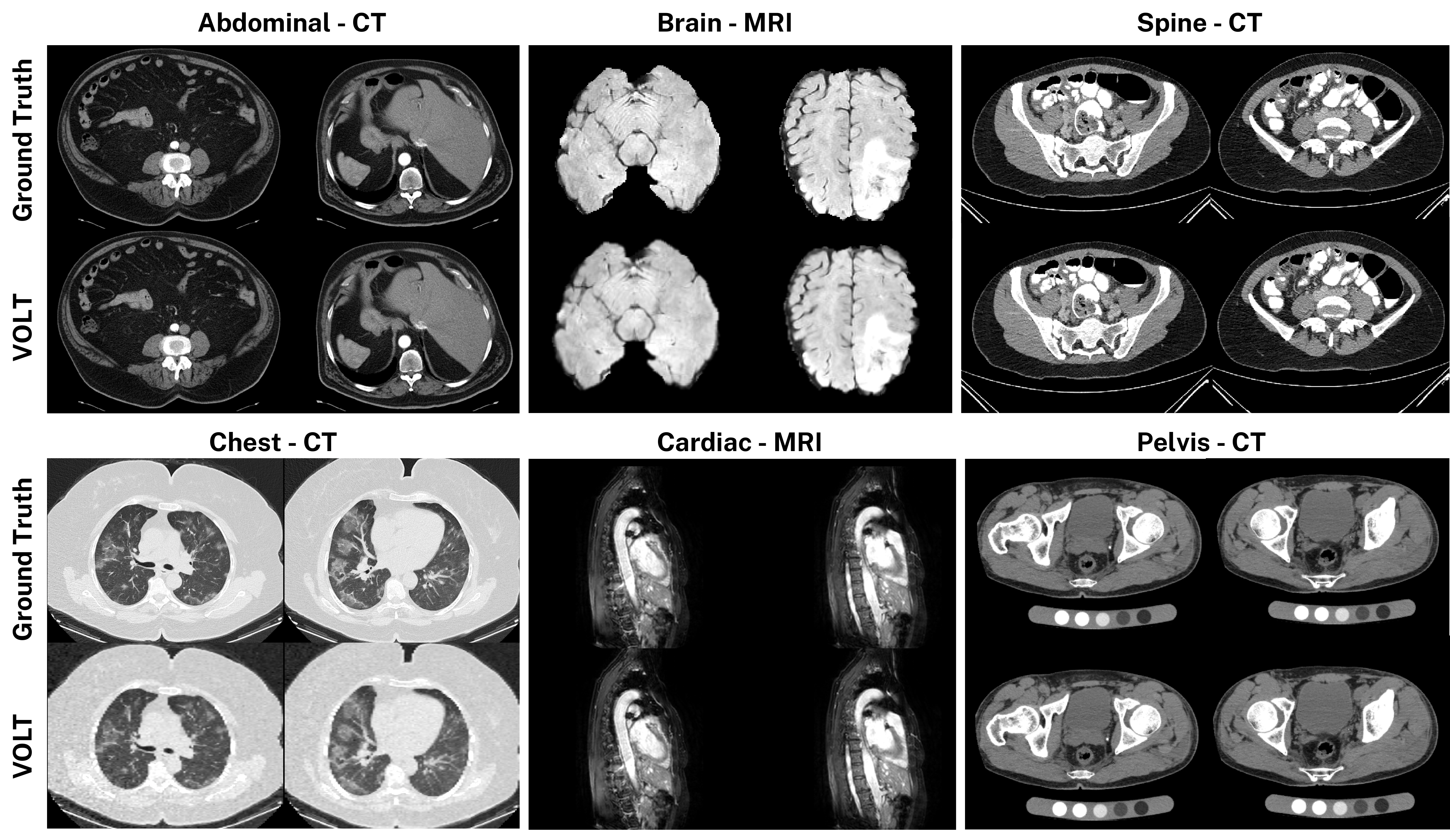}

    \caption{\textbf{3D reconstruction across anatomies and modalities.}
    \modelname{} preserves global anatomy, organ boundaries, and
    modality-specific contrast, demonstrating consistent volumetric
    fidelity.}
    \label{fig:ReconstructionMainPaper}
\end{figure*}%
}

\newcommand{\VqaAndReportGenMainPaper}{
\begin{figure*}[t]
    \centering
    \begin{subfigure}[b]{0.42\textwidth}
        \centering
        \includegraphics[width=0.95\linewidth]{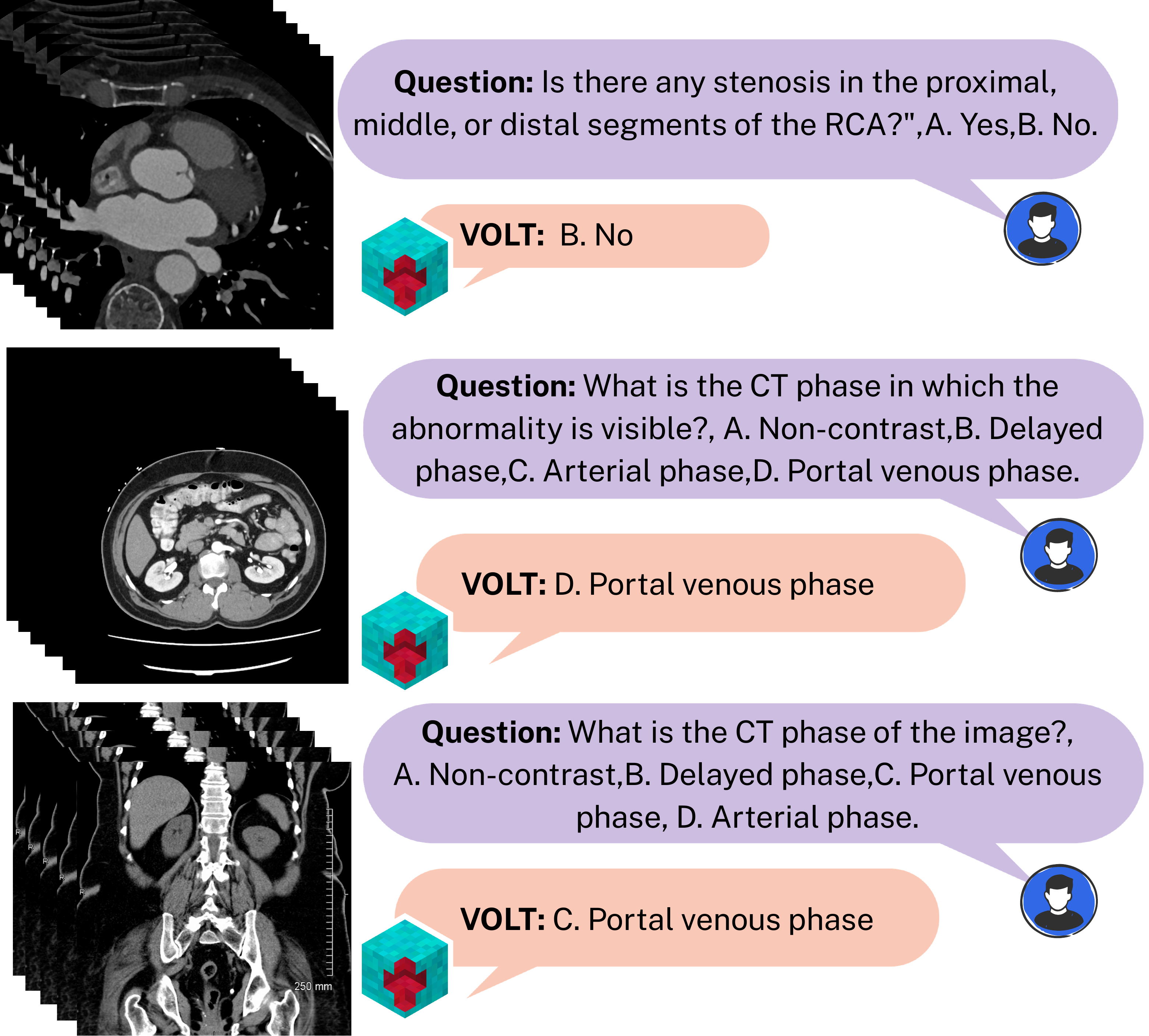}
        \caption{Closed-Ended VQA}
        \label{fig:vqa_main}
    \end{subfigure}
    \hfill
    \begin{subfigure}[b]{0.52\textwidth}
        \centering
        \includegraphics[width=0.95\linewidth]{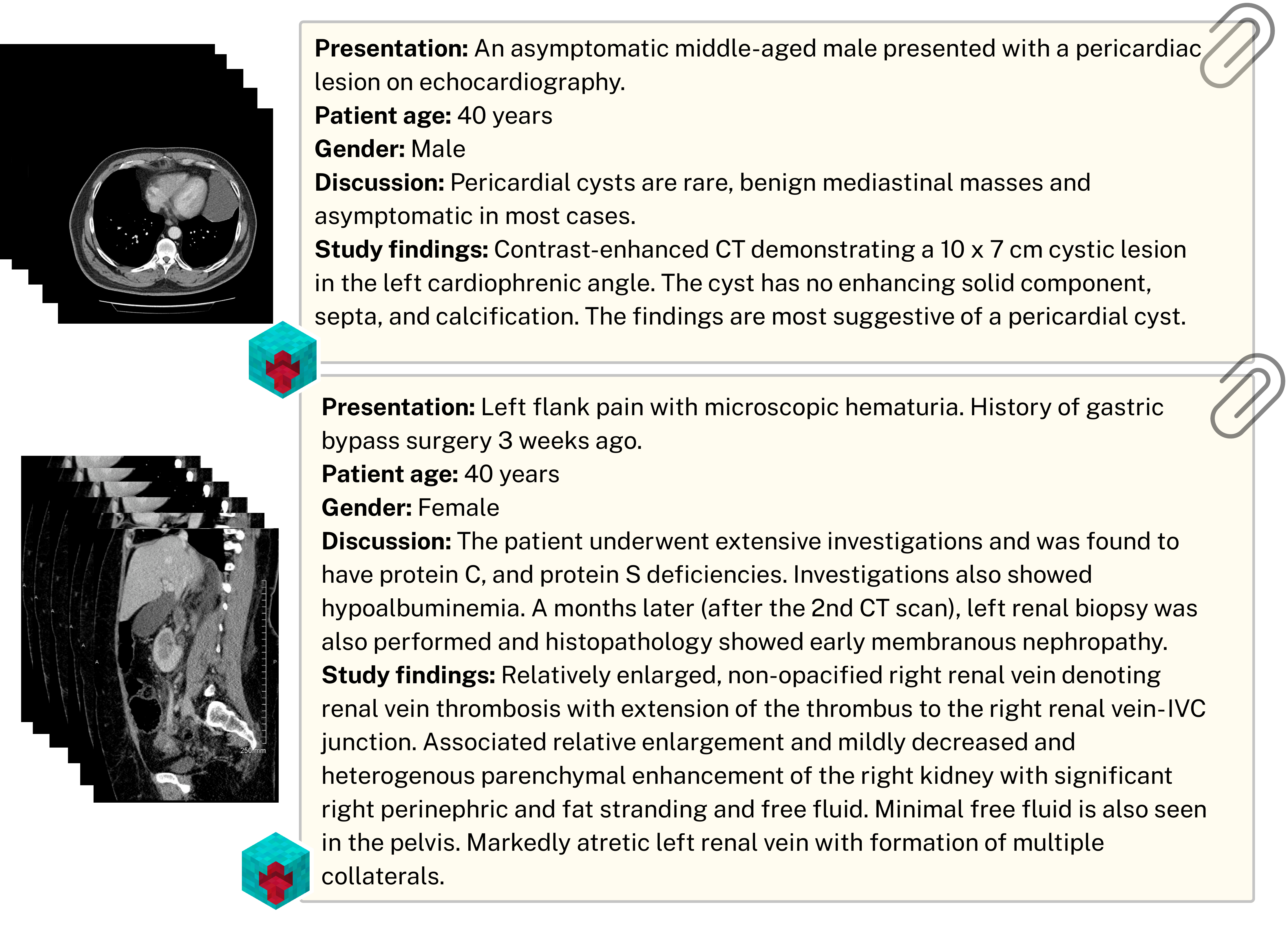}
        \caption{Report Generation}
        \label{fig:report_gen}
    \end{subfigure}

    \caption{\textbf{3D VQA and Report Generation.} \modelname{} supports anatomically grounded VQA and clinically consistent reports.}
    \label{fig:VqaAndReportGenMainPaper}
\end{figure*}
}

\newcommand{\TableReconstruction}{%
\begin{table}[tbp]
    \centering

    \caption{\textbf{Reconstruction results.}
    Mean $\pm$ standard deviation.}
    \label{tab:TableReconstruction}

    \VOLTTableStyle
    \setlength{\tabcolsep}{2.3pt}

\begin{tabular*}{\linewidth}{@{\extracolsep{\fill}}lrrrr@{}}
        \toprule
        \textbf{Method}
        & \textbf{PSNR} $\uparrow$
        & \textbf{SSIM} $\uparrow$
        & \textbf{LPIPS} $\downarrow$
        & \shortstack{\textbf{Time} $\downarrow$\\[-1pt]\textbf{(ms)}} \\
        \midrule

        VQ-VAE
        & $25.47{\pm}1.10$
        & $82.28{\pm}1.10$
        & $15.88{\pm}0.98$
        & \textbf{700} \\

        PUMIT-3D
        & $28.82{\pm}0.92$
        & $85.37{\pm}0.92$
        & $13.07{\pm}0.78$
        & 736 \\

        MedITok-2D
        & $29.92{\pm}1.33$
        & $89.02{\pm}1.63$
        & $11.56{\pm}1.23$
        & 907 \\

        MedVAE-3D
        & $30.88{\pm}1.70$
        & $87.67{\pm}1.50$
        & $12.33{\pm}1.17$
        & 875 \\

        \textbf{\modelname{}}
        & $\mathbf{35.07{\pm}0.30}$
        & $\mathbf{94.56{\pm}0.55}$
        & $\mathbf{7.81{\pm}0.47}$
        & 891 \\

        \bottomrule
    \end{tabular*}
\end{table}%
}

\newcommand{\TableSegmentation}{%
\begin{table}[t]
    \centering
    
    \caption{{\textbf{Segmentation results on BTCV
    and UKBOB.}}}
    \label{tab:TableSegmentation}
    \VOLTTableStyle
    \setlength{\tabcolsep}{2.3pt}
\begin{tabular*}{\linewidth}{@{\extracolsep{\fill}}lrrrr@{}}
        \toprule
        \textbf{Method} &
        \multicolumn{2}{c}{\textbf{BTCV (CT)}} &
        \multicolumn{2}{c}{\textbf{UKBOB (MRI)}} \\
        \cmidrule(lr){2-3}\cmidrule(lr){4-5}
        & \textbf{Dice} $\uparrow$ & \textbf{HD95} $\downarrow$
        & \textbf{Dice} $\uparrow$ & \textbf{HD95} $\downarrow$ \\
        \midrule
        \multicolumn{5}{@{}l}{\textit{Published BTCV results}} \\
        TransUNet~\citep{chen2021transunet} & 71.21 & 28.77 & -- & -- \\
        nnUNet~\citep{isensee2018nnu}       & 83.32 & 26.63 & -- & -- \\
        nnFormer~\citep{zhou2023nnformer}  & 84.57 & 25.32 & -- & -- \\
        UNITER~\citep{shaker2024unetr}      & 76.77 & 23.44 & -- & -- \\
        \midrule
        \multicolumn{5}{@{}l}{\textit{Matched frozen-encoder evaluation}} \\
        MedITok-2D~\citep{ma2025meditok}  & 76.32 & 23.17 & 69.39 & 30.37 \\
        MedVAE-3D~\citep{varma2025medvae} & 78.57 & 22.49 & 72.42 & 28.41 \\
        \textbf{\modelname}
        & \textbf{84.87} & \textbf{20.02}
        & \textbf{81.18} & \textbf{20.22} \\
        \bottomrule
    \end{tabular*}
\end{table}%
}

\newcommand{\TableSyntheticDataGeneration}{%
\begin{table}[tbp]
\centering
\caption{\textbf{Synthetic data generation} (mFVD $\downarrow$).
TRACE and BTB3D use diffusion, MAGViT-V2 is autoregressive, and VicTr uses flow matching.}
\label{tab:TableSyntheticDataGeneration}
\VOLTTableStyle
\begin{tabular*}{\linewidth}{@{\extracolsep{\fill}}lrrrr@{}}
\toprule
\textbf{Tokenizer} & \textbf{TRACE} & \textbf{BTB3D} & \textbf{MAGViT-V2} & \textbf{VicTr} \\
\midrule
MedITok & 400 & 322 & 302 & 278 \\
MedVAE & 340 & 295 & -- & 232 \\
\textbf{VOLT} & \textbf{312} & \textbf{277} & \textbf{222} & \textbf{219} \\
\bottomrule
\end{tabular*}
\end{table}%
}

\newcommand{\ModelAccuracyTable}{%
\begin{table}[tbp]
\centering
\caption{\textbf{Classification results on CirrMRI600+.}}
\label{tab:model_accuracy}
\VOLTTableStyle
\begin{tabular*}{\linewidth}{@{\extracolsep{\fill}}lr@{}}
\toprule
\textbf{Model} & \textbf{Accuracy} $\uparrow$ \\
\midrule
MedVAE & 72.88 \\
MedITok & 68.99 \\
M3D-CLIP & 73.20 \\
\textbf{VOLT} & \textbf{76.09} \\
\bottomrule
\end{tabular*}
\end{table}%
}

\newcommand{\TablesVQAReport}{%
\begin{table*}[t]
\centering
\caption{\textbf{Performance on 3D medical vision-language tasks.}
Left: report generation on M3D-Cap.
Right: closed-ended VQA on M3D-VQA.
Higher is better for all metrics.}
\label{tab:TablesVQAReport}

\VOLTTableStyle
\setlength{\tabcolsep}{2.2pt}

\begin{tabular*}{\linewidth}{
    @{\extracolsep{\fill}}
    l*{10}{r}
    @{}
}
\toprule

\multicolumn{1}{c}{\textbf{Method}}
& \multicolumn{4}{c}{
    \textbf{M3D-Cap report generation}}
& \multicolumn{6}{c}{
    \textbf{M3D-VQA closed-ended VQA}} \\
\cmidrule(lr){2-5}\cmidrule(l){6-11}

& \textbf{BLEU}
& \textbf{ROUGE}
& \textbf{METEOR}
& \makecell{\textbf{BERT}\\[-2pt]\textbf{Score}}
& \textbf{Plane}
& \textbf{Phase}
& \textbf{Organ}
& \textbf{Abnormality}
& \textbf{Location}
& \textbf{Mean} \\
\midrule

RadFM~\citep{wu2025towards}
& 12.23 & 16.49 & 11.57 & 87.93
& 19.65 & 28.70 & 16.80 & 18.92 & 14.88 & 19.79 \\

M3D-LaMed~\citep{bai2024m3d}
& 15.15 & 19.55 & 14.38 & 88.46
& 98.80 & 79.75 & 74.75 & 66.65 & 58.94 & 75.78 \\

Med3DVLM~\citep{xin2025med3dvlm}
& 36.88 & 40.25 & 36.42 & 88.11
& \textbf{99.15} & 87.50 & 77.45 & 70.17 & 64.49 & 79.75 \\

MedITok~\citep{ma2025meditok}
& 35.42 & 41.47 & 37.48 & 87.92
& 98.23 & 86.23 & 75.92 & 66.54 & 65.75 & 77.77 \\

MedVAE~\citep{varma2025medvae}
& 36.89 & 43.03 & 39.29 & 88.63
& 97.33 & 88.29 & 77.89 & 69.45 & 66.89 & 79.92 \\

\midrule
\textbf{\modelname{}}
& \textbf{38.54}
& \textbf{43.17}
& \textbf{40.12}
& \textbf{89.09}
& 98.45
& \textbf{90.15}
& \textbf{79.41}
& \textbf{71.44}
& \textbf{67.55}
& \textbf{81.39} \\

\bottomrule
\end{tabular*}
\end{table*}%
}

\newcommand{\TableVQAOpenEnded}{
\begin{table}[htbp]
\centering
\VOLTTableStyle
\caption{\textbf{Open-ended VQA results on M3D-VQA.} Higher is better for all metrics.}
\label{tab:TableVQAOpenEnded}
\begin{tabular*}{\linewidth}{@{\extracolsep{\fill}}llrrrrrr@{}}
\toprule
\textbf{Method} & \textbf{Metric} & \textbf{Plane} & \textbf{Phase} & \textbf{Organ} & \textbf{Abnormality} & \textbf{Location} & \textbf{Mean} \\ \midrule

& BLEU      & 14.24          & 14.25          & 14.24          & 15.64          & 23.58          & 16.39          \\
& ROUGE     & 25.40          & 25.41          & 25.38          & 25.38          & 29.09          & 26.13          \\
& METEOR    & 20.62          & 20.63          & 20.61          & 20.60          & 24.19          & 21.33          \\
\multirow{-4}{*}{RadFM~\citep{wu2025towards}}
& BERTScore & 92.68          & 92.04          & 86.79          & 85.84          & 86.26          & 88.72          \\ \midrule

& BLEU      & 98.37          & 74.41          & 34.20          & 15.91          & 24.00          & 49.38          \\
& ROUGE     & 98.42          & 78.63          & 37.87          & 19.27          & 27.74          & 52.39          \\
& METEOR    & 49.20          & 63.58          & 23.78          & 12.83          & 18.50          & 33.58          \\
\multirow{-4}{*}{M3D-LaMed~\citep{bai2024m3d}}
& BERTScore & 99.47          & 95.55          & 88.97          & 86.08          & 87.60          & 91.53          \\ \midrule

& BLEU      & \textbf{98.85} & 78.17          & 40.22          & 18.99          & 25.66          & 52.38          \\
& ROUGE     & \textbf{98.89} & 84.20          & 45.22          & 23.27          & 29.99          & 56.31          \\
& METEOR    & \textbf{49.43} & 68.50          & 29.32          & 16.21          & 20.32          & 36.76          \\
\multirow{-4}{*}{Med3DVLM~\citep{xin2025med3dvlm}}
& BERTScore & \textbf{99.83} & 96.47          & 90.47          & 86.27          & 87.88          & 92.18          \\ \midrule

& BLEU      & 97.32          & 79.34          & 39.82          & 19.25          & 24.31          & 52.01          \\
& ROUGE     & 98.01          & 83.27          & 45.17          & 22.12          & 27.89          & 55.29          \\
& METEOR    & 42.19          & 68.45          & 25.49          & 15.48          & 19.42          & 34.2           \\
\multirow{-4}{*}{MediTok~\citep{ma2025meditok}}
& BERTScore & 97.79          & 95.32          & 89.45          & 85.39          & 86.58          & 90.91          \\ \midrule

& BLEU      & 98.22          & 80.11          & 41.44          & 19.95          & 26.19          & 53.18          \\
& ROUGE     & 98.11          & 84.52          & 47.01          & 24.54          & 31.32          & 57.11          \\
& METEOR    & 44.01          & 69.67          & 31.21          & 18.09          & 22.01          & 36.99          \\
\multirow{-4}{*}{MedVAE~\citep{varma2025medvae}}
& BERTScore & 97.56          & 96.92          & 91.23          & 87.88          & 88.45          & 92.41          \\ \midrule

 & BLEU      & 98.45          & \textbf{81.09} & \textbf{43.43} & \textbf{21.56} & \textbf{28.11} & \textbf{54.52} \\
 & ROUGE     & 98.79          & \textbf{85.78} & \textbf{48.35} & \textbf{27.52} & \textbf{33.33} & \textbf{58.75} \\
 & METEOR    & 48.54          & \textbf{71.45} & \textbf{31.39} & \textbf{20.23} & \textbf{24.38} & \textbf{39.19} \\
\multirow{-4}{*}{\modelname{}}
& BERTScore & 98.34          & \textbf{97.83} & \textbf{93.01} & \textbf{89.35} & \textbf{89.34} & \textbf{93.57} \\ \bottomrule

\end{tabular*}
\end{table}
}

\newcommand{\TableAblationMainPaper}{%
\begin{table}[tbp]
\centering
\caption{\textbf{Architecture and quantizer ablations.}}
\label{tab:TableAblationMainPaper}
\VOLTTableStyle
\begin{tabularx}{\linewidth}{@{}>{\raggedright\arraybackslash}Xrrr@{}}
\toprule
\textbf{Configuration} & \textbf{PSNR} $\uparrow$ & \textbf{SSIM} $\uparrow$ & \textbf{LPIPS} $\downarrow$ \\
\midrule
\textbf{VOLT (full model)} & \textbf{35.07} & \textbf{94.56} & \textbf{7.81} \\
\midrule
\multicolumn{4}{@{}l}{\textit{Stage-1 corruption objective (Stage 1 only)}} \\
Augmentations & 30.09 & 89.1 & 11.03 \\
Masking & 32.57 & 90.75 & 10.15 \\
Depth Shuffle & 32.98 & 91.27 & 9.72 \\
\midrule
\multicolumn{4}{@{}l}{\textit{Stage-2 pretraining}} \\
Masking + two stages & 34.68 & 93.98 & 8.02 \\
\midrule
\multicolumn{4}{@{}l}{\textit{Alternative quantizers}} \\
VQ~\citep{van2017neural} & 30.31 & 91.08 & 10.43 \\
BSQ~\citep{zhao2024image} & 32.47 & 91.78 & 9.19 \\
LFQ~\citep{yu2023language} & 31.97 & 90.11 & 9.87 \\
RVQ~\citep{chen2010approximate} & 33.23 & 93.17 & 9.43 \\
\midrule
\multicolumn{4}{@{}l}{\textit{Additive residual refinement}} \\
LFQ + additive remainder & 34.11 & 94.04 & 8.82 \\
\bottomrule
\end{tabularx}
\end{table}%
}

\newcommand{\TableAblationSupp}{%
\begin{wraptable}{R}{0.52\textwidth}
\centering
\caption{\textbf{Effect of the training losses on reconstruction.}}
\label{tab:TableAblationSupp}
\VOLTTableStyle
\begin{tabularx}{\linewidth}{@{}>{\raggedright\arraybackslash}Xrrr@{}}
\toprule
\textbf{Configuration} & \textbf{PSNR} $\uparrow$ & \textbf{SSIM} $\uparrow$ & \textbf{LPIPS} $\downarrow$ \\
\midrule
\textbf{VOLT (full model)} & \textbf{35.07} & \textbf{94.56} & \textbf{7.81} \\
\midrule
w/o $\mathcal{L}_{\mathrm{ABSQ}}$ & 32.18 & 91.27 & 9.45 \\
w/o $\mathcal{L}_{\mathrm{PCM}}$, $\mathcal{L}_{\mathrm{semantic}}$ & 33.08 & 92.78 & 9.11 \\
w/o $\mathcal{L}_{\mathrm{PCM}}$ & 33.87 & 93.48 & 8.75 \\
w/o $\mathcal{L}_{\mathrm{shuffle}}$ & 34.12 & 93.47 & 8.81 \\
w/o $\mathcal{L}_{\mathrm{semantic}}$ & 34.22 & 94.05 & 8.92 \\
\bottomrule
\end{tabularx}
\end{wraptable}%
}

\newcommand{\SemanticAblation}{%
\begin{wraptable}{R}{0.59\textwidth}
\centering
\caption{\textbf{Stage-2 semantic distillation for report generation.}}
\label{tab:SemanticAblation}
\VOLTTableStyle
\begin{tabularx}{\linewidth}{@{}>{\raggedright\arraybackslash}Xrrrr@{}}
\toprule
\textbf{VOLT variant} & \textbf{BLEU} & \textbf{ROUGE} & \textbf{METEOR} & \textbf{BERTScore} \\
\midrule
Stage 2 & \textbf{38.54} & \textbf{43.17} & \textbf{40.12} & \textbf{89.09} \\
Stage 1 & 36.89 & 42.02 & 38.75 & 87.89 \\
Stage 2 w/o $\mathcal{L}_{\mathrm{semantic}}$ & 37.11 & 41.43 & 38.75 & 86.92 \\
\bottomrule
\end{tabularx}
\end{wraptable}%
}

\newcommand{\TeacherAblation}{%
\begin{table}[t]
\centering
\caption{\textbf{Dependence on the pretrained semantic teacher.}
(a) Frozen teacher features used directly as latent representations with the same reconstruction interface.
(b) Alternative Stage-2 teachers with all other architecture and training settings fixed.}
\label{tab:TeacherAblationTable}
\VOLTTableStyle
\begin{minipage}[t]{0.485\linewidth}
\centering
\textbf{(a) Frozen teacher features}\par\vspace{4pt}
\begin{tabular*}{\linewidth}{@{\extracolsep{\fill}}lrrrr@{}}
\toprule
\textbf{Representation} & \textbf{PSNR} $\uparrow$ & \textbf{SSIM} $\uparrow$ & \textbf{LPIPS} $\downarrow$ & \textbf{r-FID} $\downarrow$ \\
\midrule
HSENet-3D~\citep{shi2025hsenet} & 28.27 & 80.18 & 13.37 & \textbf{16.67} \\
CT-CLIP-3D~\citep{hamamci2024foundation} & 25.25 & 79.37 & 14.02 & 17.89 \\
M3D-CLIP~\citep{bai2024m3d} & \textbf{29.37} & \textbf{82.22} & \textbf{11.28} & 17.01 \\
\bottomrule
\end{tabular*}
\end{minipage}\hfill
\begin{minipage}[t]{0.485\linewidth}
\centering
\textbf{(b) Alternative Stage-2 teachers}\par\vspace{4pt}
\begin{tabular*}{\linewidth}{@{\extracolsep{\fill}}lrrrr@{}}
\toprule
\textbf{Stage-2 teacher} & \textbf{PSNR} $\uparrow$ & \textbf{SSIM} $\uparrow$ & \textbf{LPIPS} $\downarrow$ & \textbf{r-FID} $\downarrow$ \\
\midrule
HSENet-3D~\citep{shi2025hsenet} & \textbf{35.17} & 92.25 & \textbf{7.45} & 9.27 \\
CT-CLIP-3D~\citep{hamamci2024foundation} & 33.29 & 91.56 & 8.39 & 10.29 \\
M3D-CLIP~\citep{bai2024m3d} & 35.07 & \textbf{94.56} & 7.81 & \textbf{8.88} \\
\bottomrule
\end{tabular*}
\end{minipage}
\end{table}%
}

\newcommand{\DownstreamAblation}{%
\begin{table}[tbp]
\centering
\caption{\textbf{Component-wise downstream ablation.} Accuracy is measured on CirrMRI600+ and M3D-VQA. Semantic distillation and PCM are ablated in Stage 2.}
\label{tab:DownstreamAblation}
\VOLTTableStyle
\setlength{\tabcolsep}{2pt}
\begin{tabularx}{\linewidth}{@{}>{\raggedright\arraybackslash}Xrrrr@{}}
\toprule
\textbf{VOLT variant}
& \shortstack{\textbf{BTCV}\\\textbf{Dice} $\uparrow$}
& \shortstack{\textbf{BTCV}\\\textbf{HD95} $\downarrow$}
& \shortstack{\textbf{CirrMRI}\\\textbf{Acc.} $\uparrow$}
& \shortstack{\textbf{M3D-VQA}\\\textbf{Acc.} $\uparrow$} \\
\midrule
\textbf{Full model} & \textbf{84.87} & \textbf{20.02} & \textbf{76.09} & \textbf{81.39} \\
w/o Stage 2 & 80.24 & 25.11 & 71.03 & 77.01 \\
w/o semantic loss & 83.18 & 23.44 & 73.28 & 78.72 \\
w/o PCM & 83.27 & 24.08 & 72.28 & 78.17 \\
w/o Depth Shuffle & 82.08 & 25.12 & 72.45 & 77.96 \\
BSQ for ABSQ & 81.27 & 25.36 & 72.37 & 77.16 \\
\bottomrule
\end{tabularx}
\end{table}%
}

\newcommand{\VOLTAnatomyBarChart}{%
\begingroup
\definecolor{VOLTTrain}{HTML}{287BA5}
\definecolor{VOLTVal}{HTML}{DD8A3D}
\begin{tikzpicture}[x=\linewidth,y=1pt,font=\fontsize{8}{9.5}\selectfont]
\path[use as bounding box] (0,0) rectangle (1,173);
\draw[gray!25,line width=.4pt] (0.22500,30) -- (0.22500,159);
\draw[gray!65,line width=.4pt] (0.22500,30) -- (0.22500,27.5);
\node[anchor=north,inner sep=0pt,font=\fontsize{7.5}{9}\selectfont] at (0.22500,25) {10};
\draw[gray!25,line width=.4pt] (0.40117,30) -- (0.40117,159);
\draw[gray!65,line width=.4pt] (0.40117,30) -- (0.40117,27.5);
\node[anchor=north,inner sep=0pt,font=\fontsize{7.5}{9}\selectfont] at (0.40117,25) {100};
\draw[gray!25,line width=.4pt] (0.57734,30) -- (0.57734,159);
\draw[gray!65,line width=.4pt] (0.57734,30) -- (0.57734,27.5);
\node[anchor=north,inner sep=0pt,font=\fontsize{7.5}{9}\selectfont] at (0.57734,25) {1k};
\draw[gray!25,line width=.4pt] (0.75351,30) -- (0.75351,159);
\draw[gray!65,line width=.4pt] (0.75351,30) -- (0.75351,27.5);
\node[anchor=north,inner sep=0pt,font=\fontsize{7.5}{9}\selectfont] at (0.75351,25) {10k};
\draw[gray!25,line width=.4pt] (0.92968,30) -- (0.92968,159);
\draw[gray!65,line width=.4pt] (0.92968,30) -- (0.92968,27.5);
\node[anchor=north,inner sep=0pt,font=\fontsize{7.5}{9}\selectfont] at (0.92968,25) {100k};
\draw[gray!65,line width=.4pt] (.225,30) -- (.99,30);
\node[inner sep=0pt] at (.6075,6) {Volumes (log scale)};
\fill[VOLTTrain] (.34,165.2) rectangle (.38,170.8);
\node[anchor=west,inner sep=0pt] at (.40,168) {Train};
\fill[VOLTVal] (.59,165.2) rectangle (.63,170.8);
\node[anchor=west,inner sep=0pt] at (.65,168) {Validation};
\node[anchor=east,inner sep=0pt] at (.20,150) {Chest};
\fill[VOLTTrain] (.225,150.3) rectangle (0.87157,155.7);
\node[anchor=west,inner sep=0pt,xshift=3pt,font=\fontsize{7.4}{8.5}\selectfont] at (0.87157,153) {46,789};
\fill[VOLTVal] (.225,144.3) rectangle (0.76481,149.7);
\node[anchor=west,inner sep=0pt,xshift=3pt,font=\fontsize{7.4}{8.5}\selectfont] at (0.76481,147) {11,592};
\node[anchor=east,inner sep=0pt] at (.20,131) {Abdomen};
\fill[VOLTTrain] (.225,131.3) rectangle (0.73120,136.7);
\node[anchor=west,inner sep=0pt,xshift=3pt,font=\fontsize{7.4}{8.5}\selectfont] at (0.73120,134) {7,471};
\fill[VOLTVal] (.225,125.3) rectangle (0.62808,130.7);
\node[anchor=west,inner sep=0pt,xshift=3pt,font=\fontsize{7.4}{8.5}\selectfont] at (0.62808,128) {1,941};
\node[anchor=east,inner sep=0pt] at (.20,112) {Brain};
\fill[VOLTTrain] (.225,112.3) rectangle (0.66116,117.7);
\node[anchor=west,inner sep=0pt,xshift=3pt,font=\fontsize{7.4}{8.5}\selectfont] at (0.66116,115) {2,991};
\fill[VOLTVal] (.225,106.3) rectangle (0.55461,111.7);
\node[anchor=west,inner sep=0pt,xshift=3pt,font=\fontsize{7.4}{8.5}\selectfont] at (0.55461,109) {743};
\node[anchor=east,inner sep=0pt] at (.20,93) {Whole body};
\fill[VOLTTrain] (.225,93.3) rectangle (0.58750,98.7);
\node[anchor=west,inner sep=0pt,xshift=3pt,font=\fontsize{7.4}{8.5}\selectfont] at (0.58750,96) {1,142};
\fill[VOLTVal] (.225,87.3) rectangle (0.48699,92.7);
\node[anchor=west,inner sep=0pt,xshift=3pt,font=\fontsize{7.4}{8.5}\selectfont] at (0.48699,90) {307};
\node[anchor=east,inner sep=0pt] at (.20,74) {Spine};
\fill[VOLTTrain] (.225,74.3) rectangle (0.48315,79.7);
\node[anchor=west,inner sep=0pt,xshift=3pt,font=\fontsize{7.4}{8.5}\selectfont] at (0.48315,77) {292};
\fill[VOLTVal] (.225,68.3) rectangle (0.38599,73.7);
\node[anchor=west,inner sep=0pt,xshift=3pt,font=\fontsize{7.4}{8.5}\selectfont] at (0.38599,71) {82};
\node[anchor=east,inner sep=0pt] at (.20,55) {Pelvis};
\fill[VOLTTrain] (.225,55.3) rectangle (0.42525,60.7);
\node[anchor=west,inner sep=0pt,xshift=3pt,font=\fontsize{7.4}{8.5}\selectfont] at (0.42525,58) {137};
\fill[VOLTVal] (.225,49.3) rectangle (0.33295,54.7);
\node[anchor=west,inner sep=0pt,xshift=3pt,font=\fontsize{7.4}{8.5}\selectfont] at (0.33295,52) {41};
\node[anchor=east,inner sep=0pt] at (.20,36) {Heart};
\fill[VOLTTrain] (.225,36.3) rectangle (0.39805,41.7);
\node[anchor=west,inner sep=0pt,xshift=3pt,font=\fontsize{7.4}{8.5}\selectfont] at (0.39805,39) {96};
\fill[VOLTVal] (.225,30.3) rectangle (0.29198,35.7);
\node[anchor=west,inner sep=0pt,xshift=3pt,font=\fontsize{7.4}{8.5}\selectfont] at (0.29198,33) {24};
\end{tikzpicture}
\endgroup
}

\newcommand{\PretrainingDatasetsSunburst}{%
\begin{figure}[H]
    \centering
    \begin{subfigure}{0.49\linewidth}
        \centering
        \includegraphics[width=\linewidth]{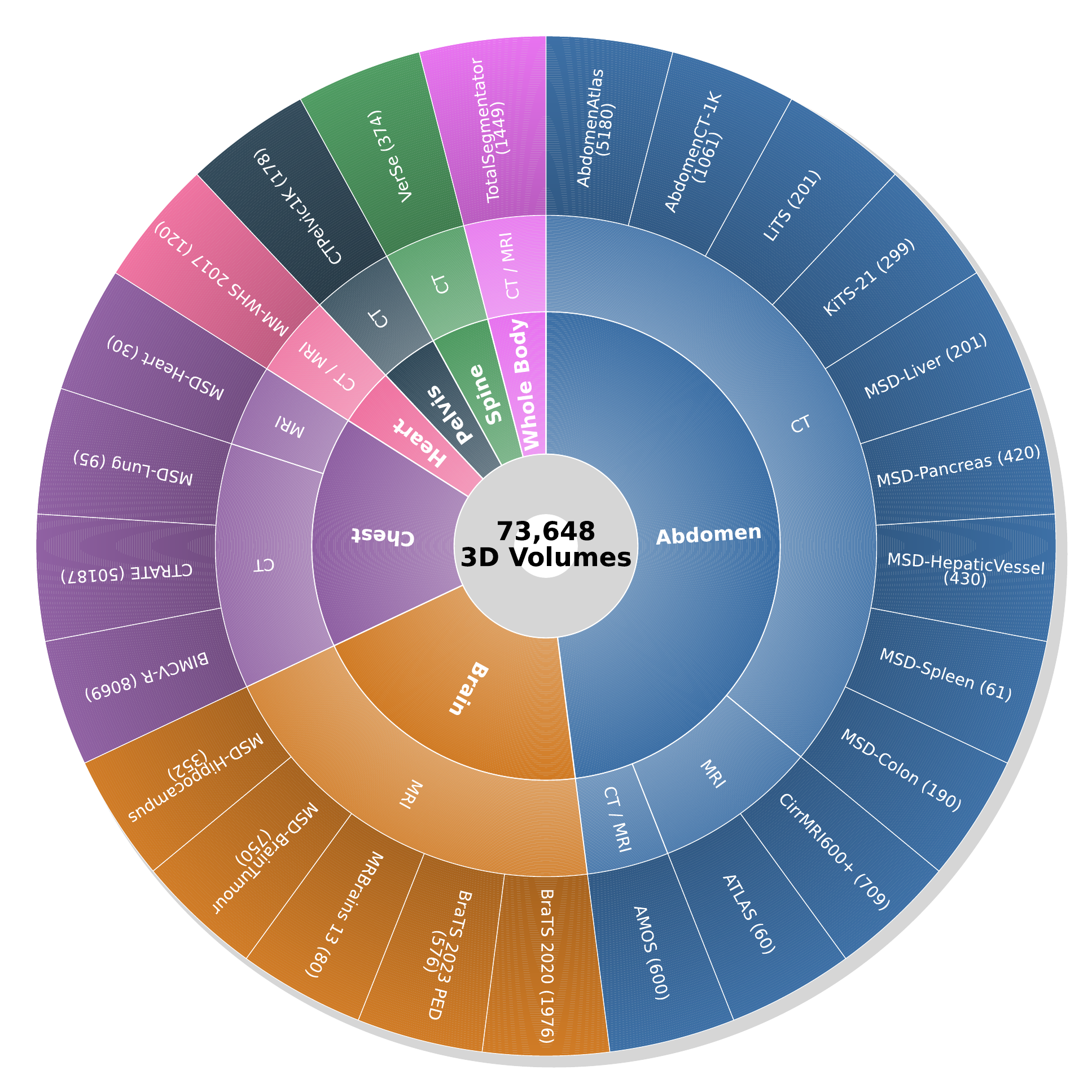}
    \end{subfigure}\hfill
    \begin{subfigure}{0.49\linewidth}
        \centering
        \includegraphics[width=\linewidth]{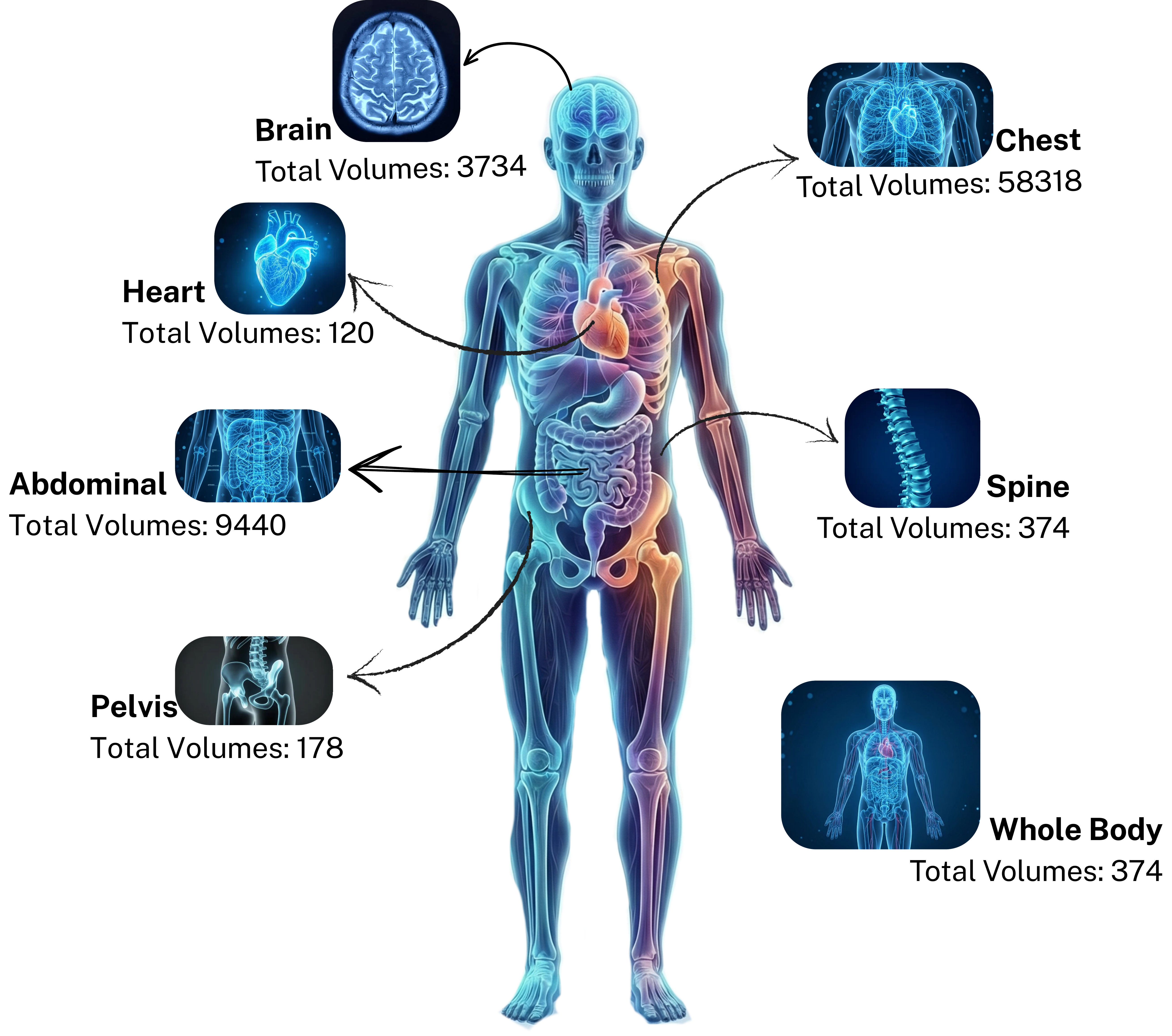}
    \end{subfigure}

    \caption{\textbf{\modelname{} pretraining corpus.}
    Distribution of 73,648 3D volumes, spanning seven anatomical regions:
    brain, chest, abdominal, spine, heart, pelvis, and whole-body curated
    from 25 publicly available CT and MRI datasets.}
    \label{fig:pretraining_and_anatomical_area}
\end{figure}%
}

\newcommand{\PretrainingDatasetsTrainValAndWordCloud}{%
\begin{figure}[t]
    \centering
    \begin{subfigure}[b]{0.56\linewidth}
        \centering
        \parbox[c][173pt][c]{\linewidth}{\VOLTAnatomyBarChart}
        \caption{Training and validation volumes.}
        \label{fig:PretrainingDatasets_train_val_splits}
    \end{subfigure}\hfill
    \begin{subfigure}[b]{0.42\linewidth}
        \centering
        \parbox[c][173pt][c]{\linewidth}{\includegraphics[width=\linewidth]{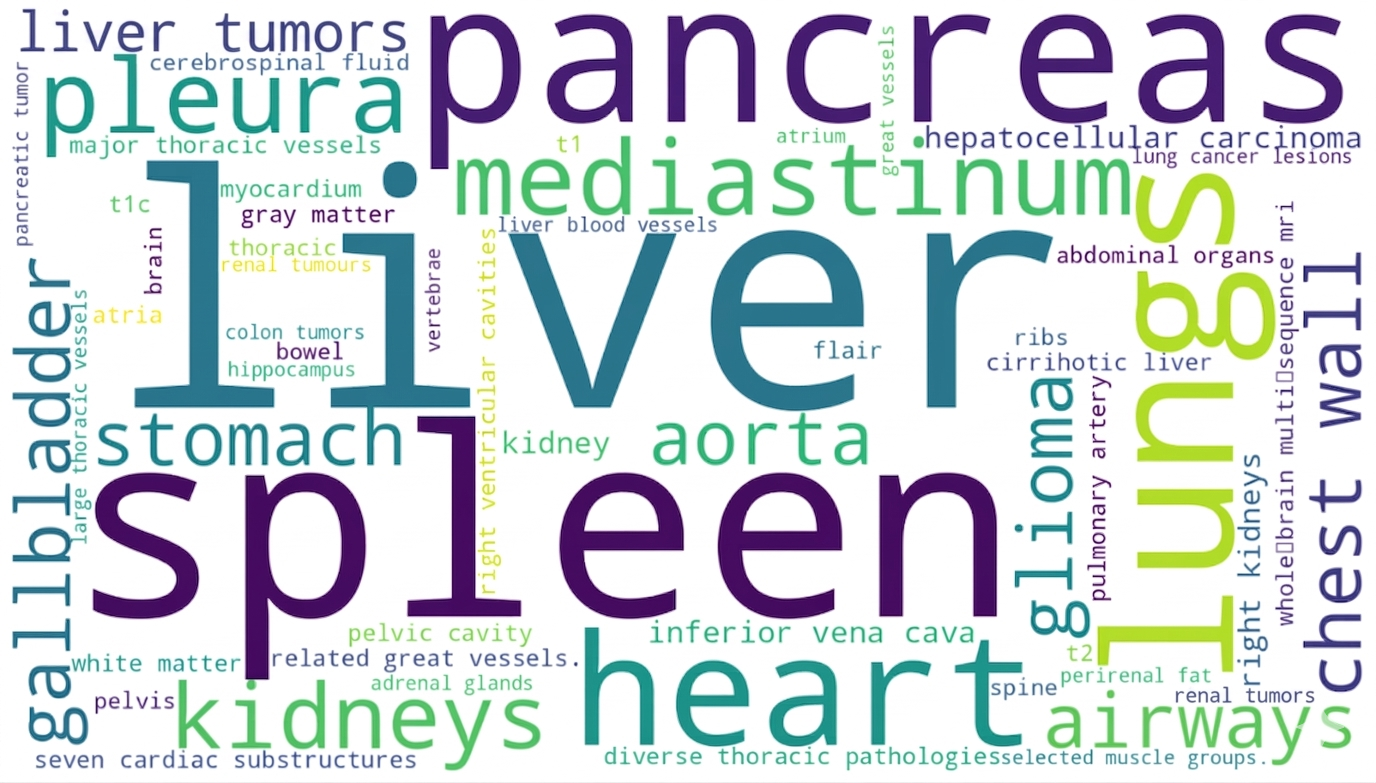}}
        \caption{Anatomical term coverage.}
        \label{fig:PretrainingDatasets_word_cloud}
    \end{subfigure}
    \caption{\textbf{Dataset statistics and anatomical coverage.}
    \textbf{(a)} Training and validation counts across the seven anatomical regions in the 73,648-volume pretraining corpus. Blue and orange bars denote training and validation volumes, respectively. The horizontal axis is logarithmic, and bar-end labels report the exact counts.
    \textbf{(b)} Word cloud summarizing organ- and region-level terms represented in the corpus.}
\end{figure}%
}

\newcommand{\AblationGraphs}{%
\begin{figure}[t]
    \centering
    {\small\sffamily\bfseries (a) Effective codebook size\par}
    \vspace{2pt}
    {\footnotesize\sffamily
      \makebox[0.333\linewidth]{PSNR $\uparrow$}%
      \makebox[0.333\linewidth]{SSIM $\uparrow$}%
      \makebox[0.333\linewidth]{LPIPS $\downarrow$}\par}
    \vspace{1pt}
    \includegraphics[width=\linewidth,trim=0bp 732.75bp 0bp 205bp,clip]{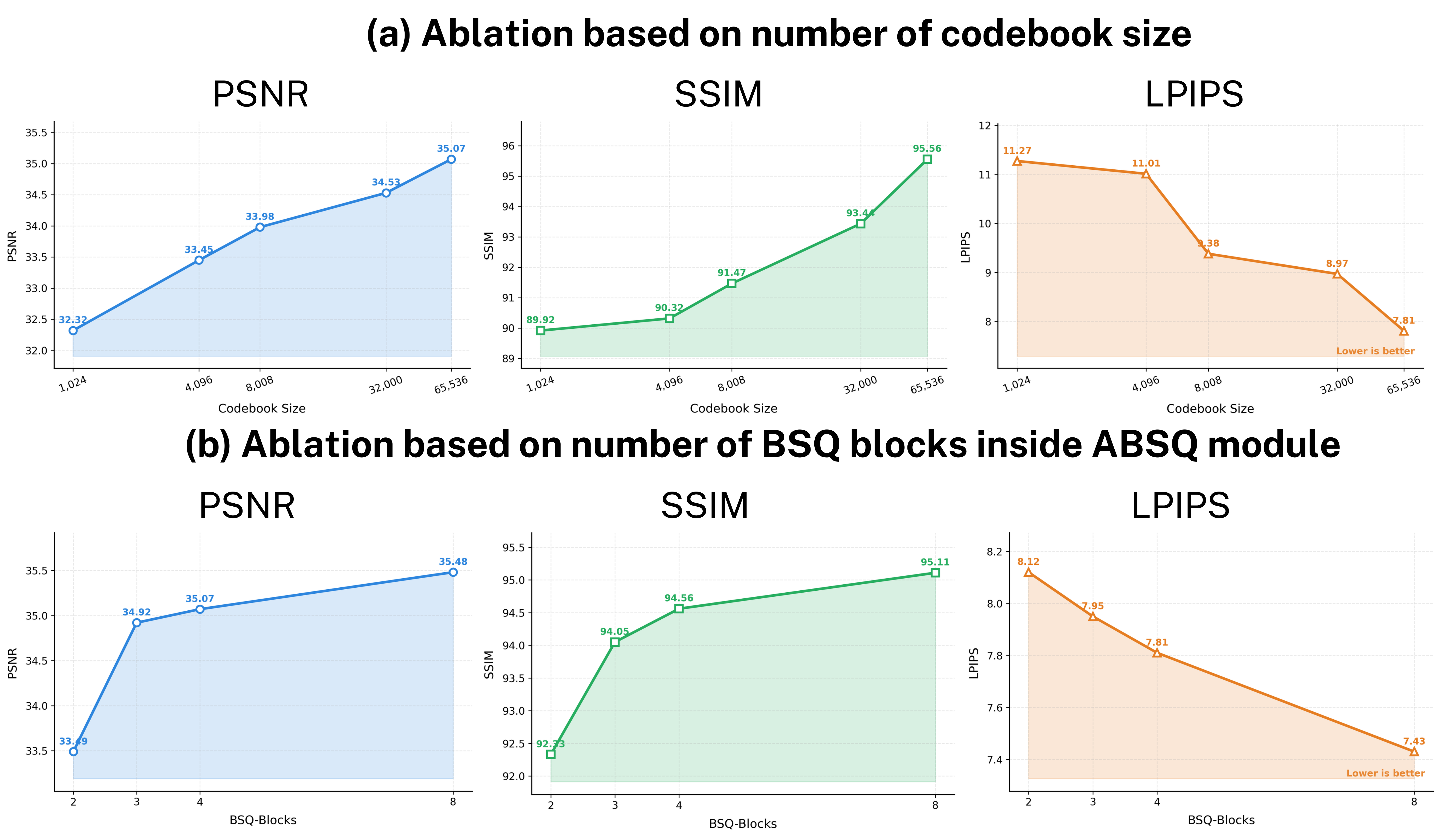}\par
    \vspace{5pt}
    {\small\sffamily\bfseries (b) Number of BSQ blocks in ABSQ\par}
    \vspace{2pt}
    {\footnotesize\sffamily
      \makebox[0.333\linewidth]{PSNR $\uparrow$}%
      \makebox[0.333\linewidth]{SSIM $\uparrow$}%
      \makebox[0.333\linewidth]{LPIPS $\downarrow$}\par}
    \vspace{1pt}
    \includegraphics[width=\linewidth,trim=0bp 0bp 0bp 930bp,clip]{assets/figures/ablation_graphs.pdf}
    \caption{\textbf{Effect of discrete capacity and residual quantization depth on volumetric reconstruction.}
    \textbf{(a)} Varying the effective codebook size of ABSQ from 1,024 to 65,536.
    \textbf{(b)} Varying the number of BSQ blocks within ABSQ from 2 to 8.
    Each row reports peak signal-to-noise ratio (PSNR), structural similarity (SSIM), and learned perceptual image patch similarity (LPIPS) for reconstructed CT/MRI volumes.
    Higher PSNR and SSIM and lower LPIPS indicate better reconstruction fidelity.
    Increasing either codebook capacity or the number of residual quantization blocks improves reconstruction across all three metrics.}
    \label{fig:AblationGraphs}
\end{figure}%
}

\newcommand{\VoxelSpacing}{
  \begin{figure}[tbp]
    \centering
    \includegraphics[width=0.62\linewidth]{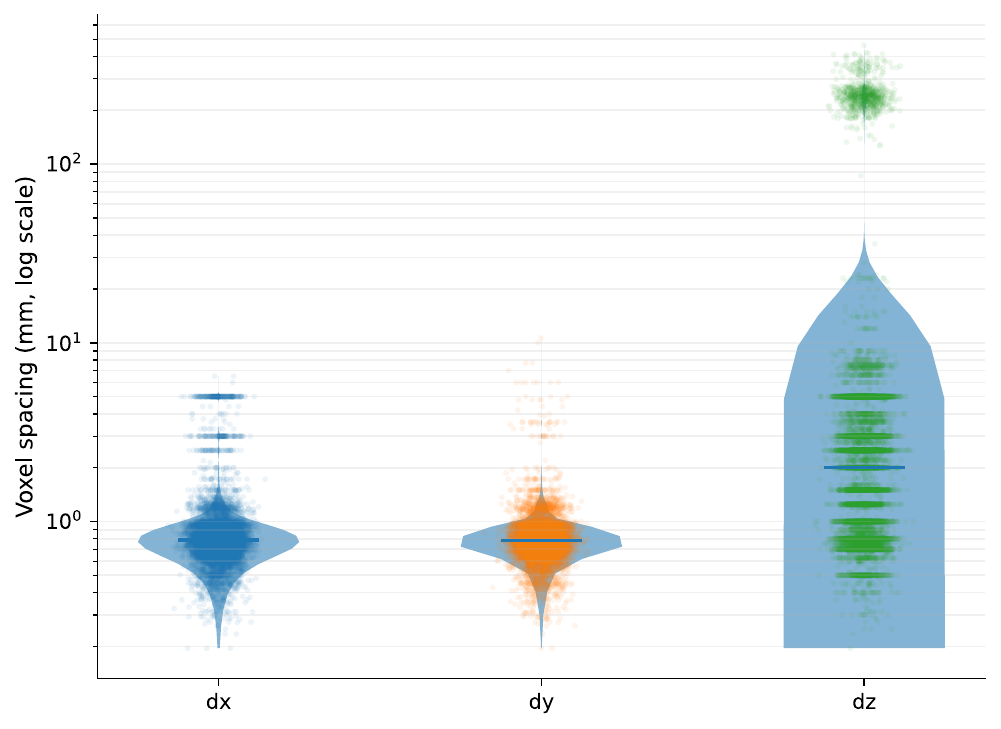}
    \caption{\textbf{Voxel spacing distribution of the pre-training corpus.}}
    \label{fig:VoxelSpacing}
  \end{figure}
}

\newcommand{\AttnMaps}{
  \begin{figure}[tbp]
    \centering
    \includegraphics[width=0.62\linewidth]{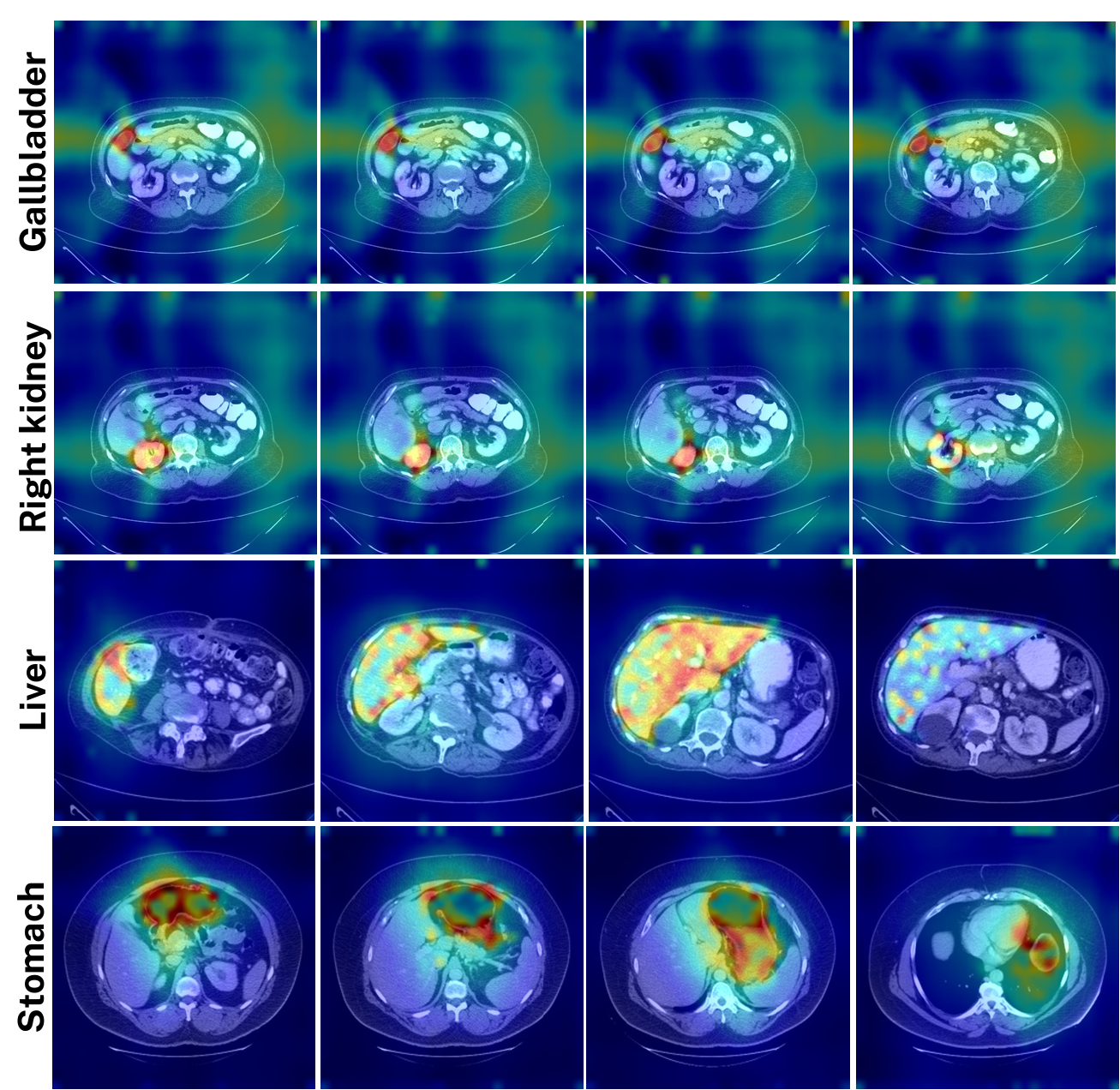}
    \caption{\textbf{Text-conditioned anatomical localization with \modelname{}.}
    Rows correspond to the organ prompts ``gallbladder,'' ``right kidney,'' ``liver,'' and ``stomach''; columns show representative CT slices for each prompt.
    Prompts are encoded by the frozen M3D-CLIP text encoder and matched to \modelname{}'s visual latent features. Backpropagating the matching score produces Grad-CAM-style relevance maps, overlaid on the input slices. Warmer colors indicate greater relevance to the queried organ, providing a qualitative view of the anatomical information accessible in the learned representation.}
    \label{fig:AttnMaps}
  \end{figure}
}

\newcommand{\TSNE}{%
\begin{figure}[tbp]
    \centering
    \begin{subfigure}[b]{0.24\linewidth}
        \centering
        \parbox[c][100pt][c]{\linewidth}{\centering\includegraphics[width=\linewidth,height=100pt,keepaspectratio,trim=0bp 373.75bp 371.25bp 0bp,clip]{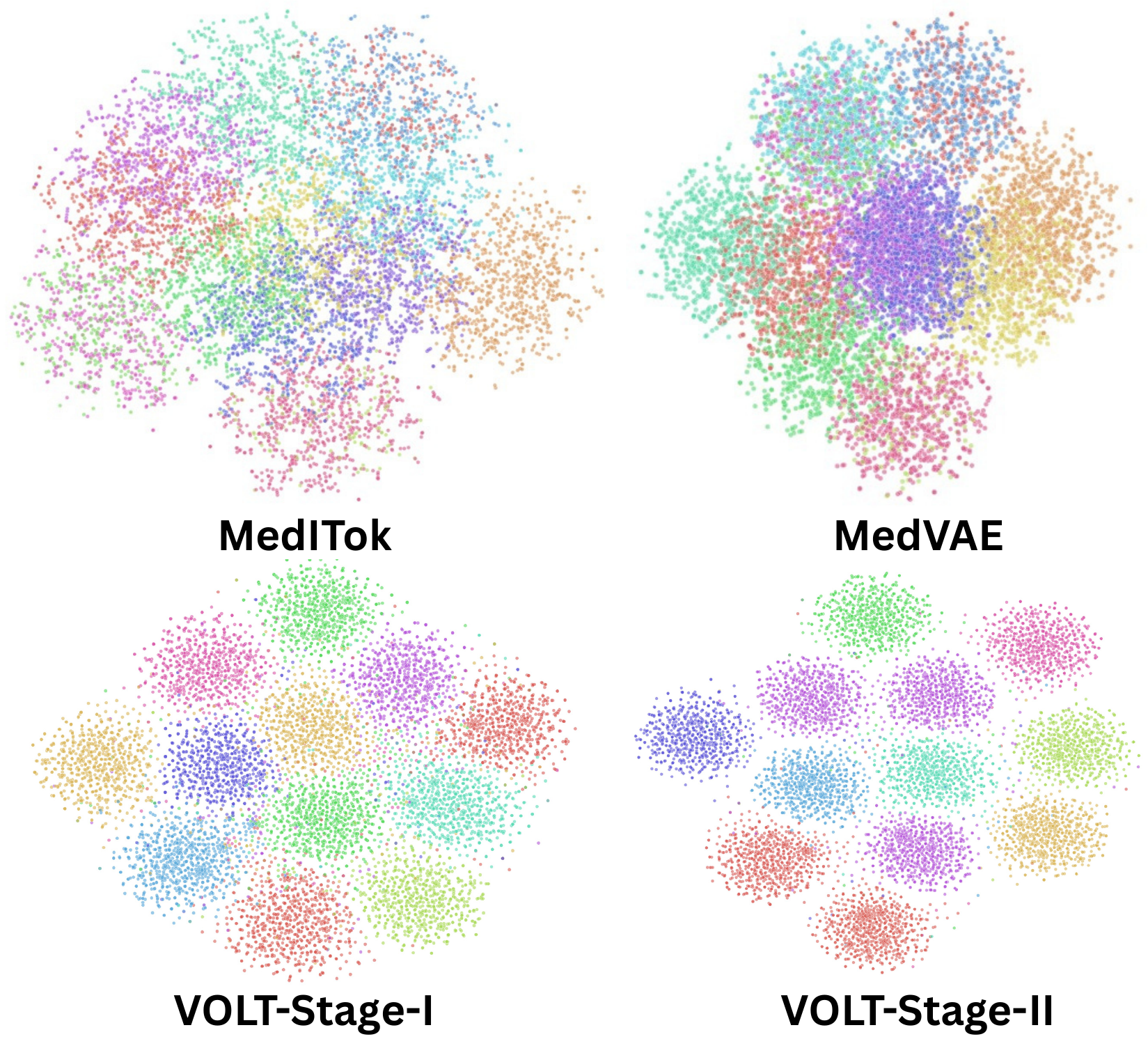}}
        \caption{MedITok}
    \end{subfigure}\hfill
    \begin{subfigure}[b]{0.24\linewidth}
        \centering
        \parbox[c][100pt][c]{\linewidth}{\centering\includegraphics[width=\linewidth,height=100pt,keepaspectratio,trim=430bp 373.75bp 0bp 0bp,clip]{assets/figures/TSNE.pdf}}
        \caption{MedVAE}
    \end{subfigure}\hfill
    \begin{subfigure}[b]{0.24\linewidth}
        \centering
        \parbox[c][100pt][c]{\linewidth}{\centering\includegraphics[width=\linewidth,height=100pt,keepaspectratio,trim=0bp 45.75bp 371.25bp 389bp,clip]{assets/figures/TSNE.pdf}}
        \caption{\modelname{} Stage 1}
    \end{subfigure}\hfill
    \begin{subfigure}[b]{0.24\linewidth}
        \centering
        \parbox[c][100pt][c]{\linewidth}{\centering\includegraphics[width=\linewidth,height=100pt,keepaspectratio,trim=430bp 45.75bp 0bp 389bp,clip]{assets/figures/TSNE.pdf}}
        \caption{\modelname{} Stage 2}
    \end{subfigure}
    \caption{\textbf{Anatomical organization of the learned latent space.}
    t-SNE projections of 16-dimensional encoder embeddings from the validation set for \textbf{(a)} MedITok, \textbf{(b)} MedVAE, \textbf{(c)} \modelname{} after Stage 1, and \textbf{(d)} \modelname{} after Stage 2.
    Each point represents a 3D volume, and colors denote anatomical regions. All methods use the same t-SNE settings. The projections show greater overlap for the baseline representations and more compact, separated groups after \modelname{}'s Stage-2 semantic refinement.}
    \label{fig:TSNE}
\end{figure}%
}

\newcommand{\BrainMRISupp}{
\begin{figure}[t]
    \centering
    \includegraphics[width=\linewidth]{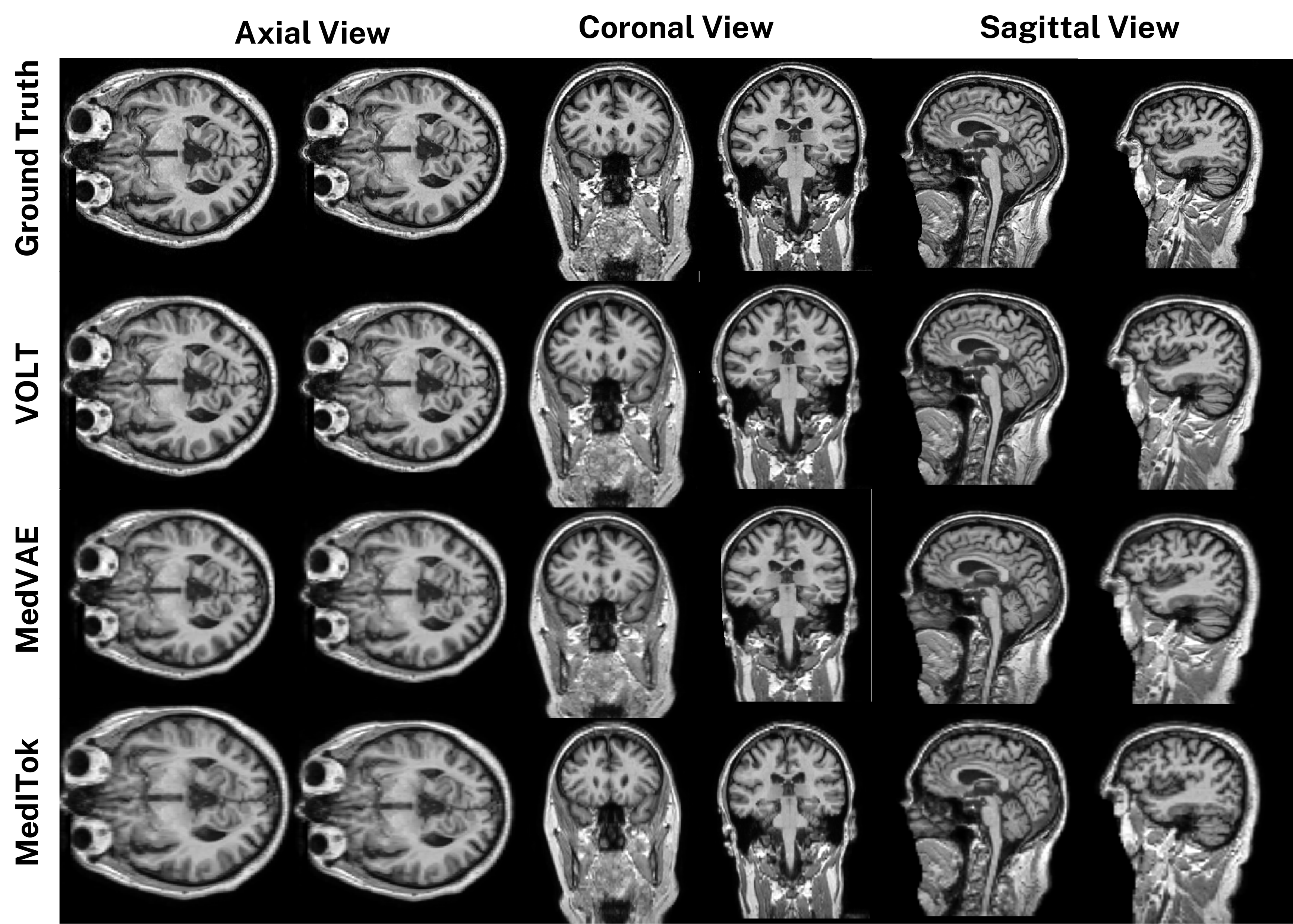}
    \caption{\textbf{Brain MRI reconstruction} across axial, coronal, and sagittal planes.}
    \label{fig:BrainMRISupp}
\end{figure}
}

\newcommand{\ChestCTSupp}{
\begin{figure}[t]
    \centering
    \includegraphics[width=\linewidth]{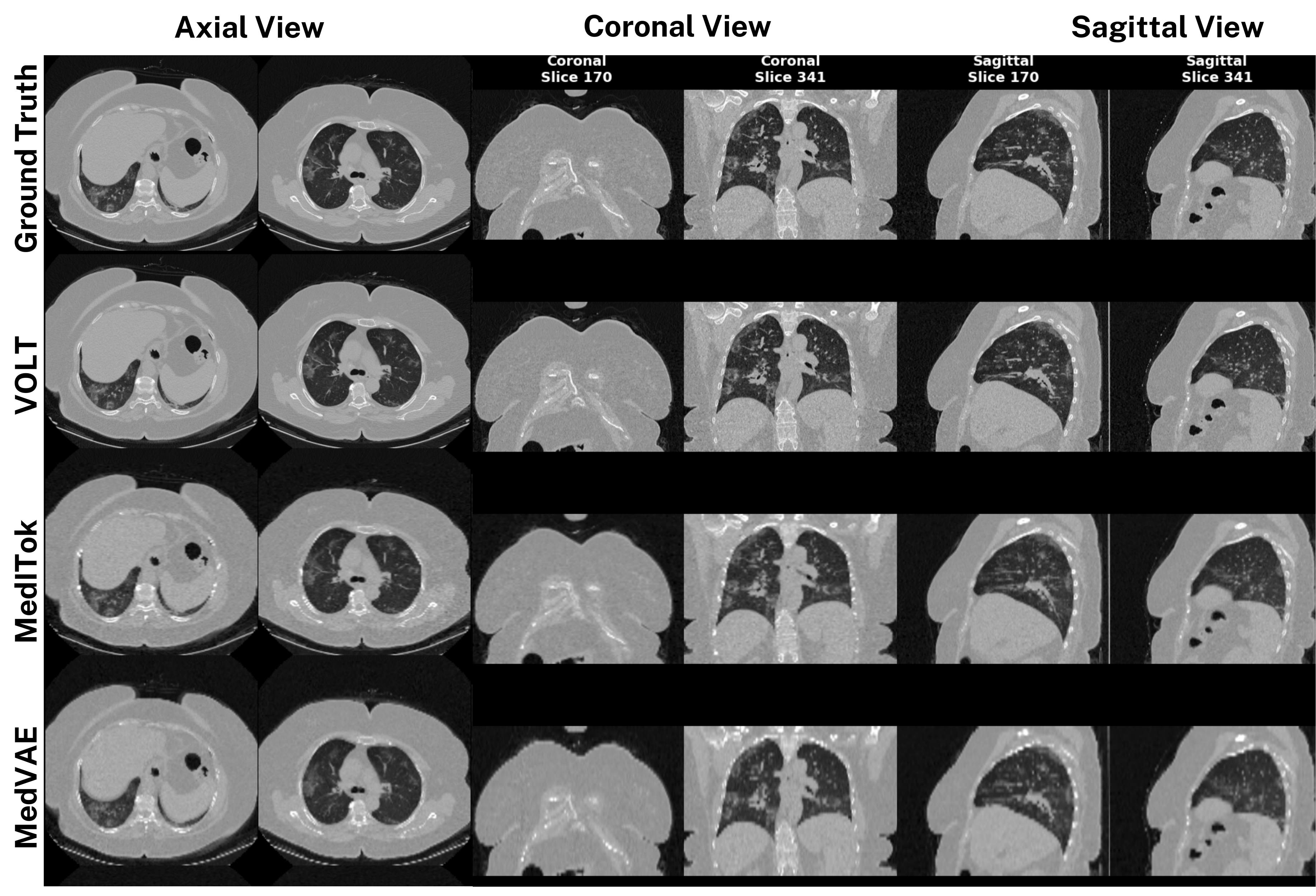}
    \caption{\textbf{Chest CT reconstruction} across axial, coronal, and sagittal planes.}
    \label{fig:ChestCTSupp}
\end{figure}
}

\newcommand{\AbdominalCTSupp}{
\begin{figure}[t]
    \centering
    \includegraphics[width=\linewidth]{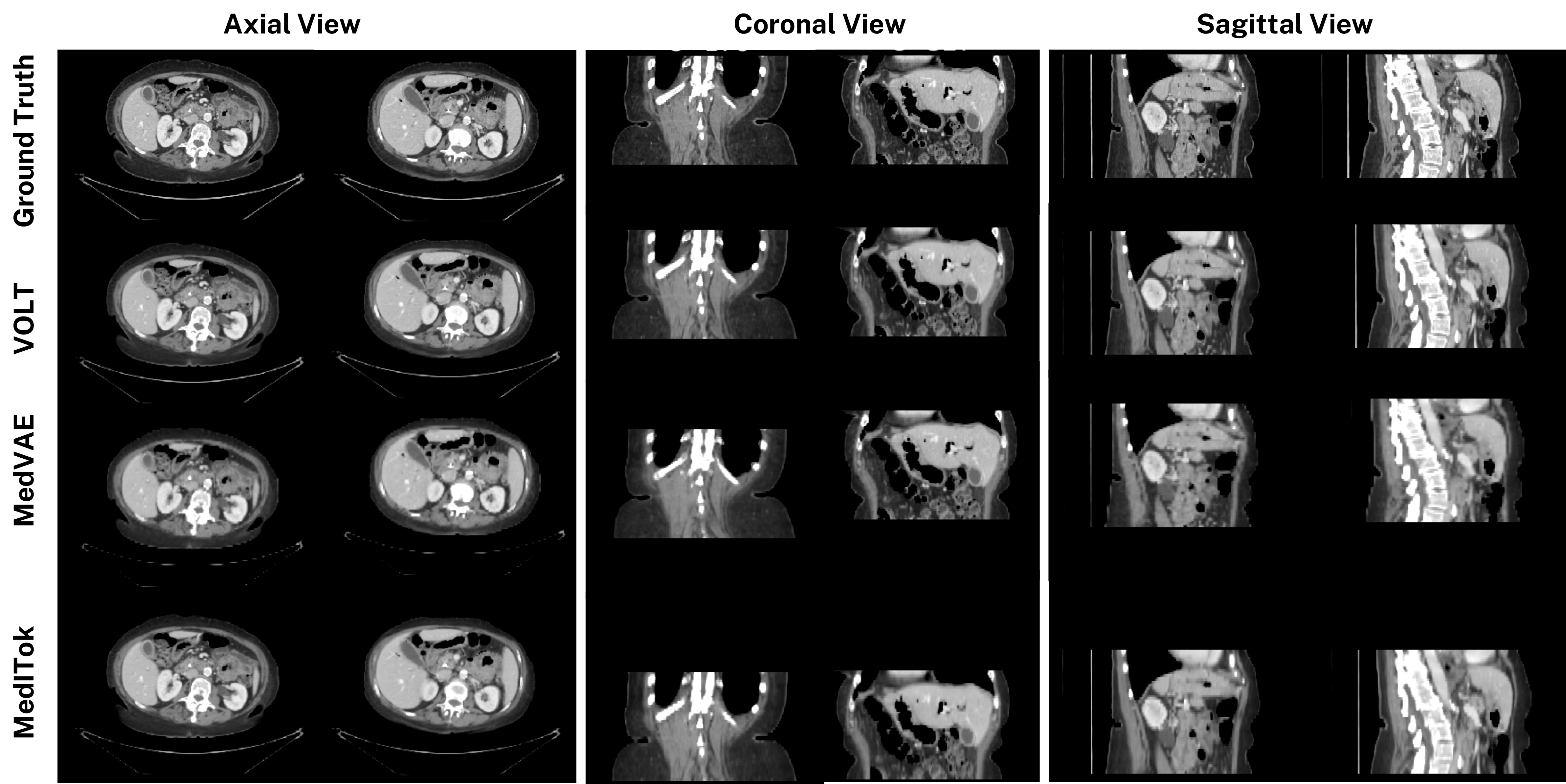}
    \caption{\textbf{Abdominal CT reconstruction} across axial, coronal, and sagittal planes.}
    \label{fig:AbdominalCTSupp}
\end{figure}
}

\newcommand{\PelvisCTSupp}{
\begin{figure}[t]
    \centering
    \includegraphics[width=\linewidth]{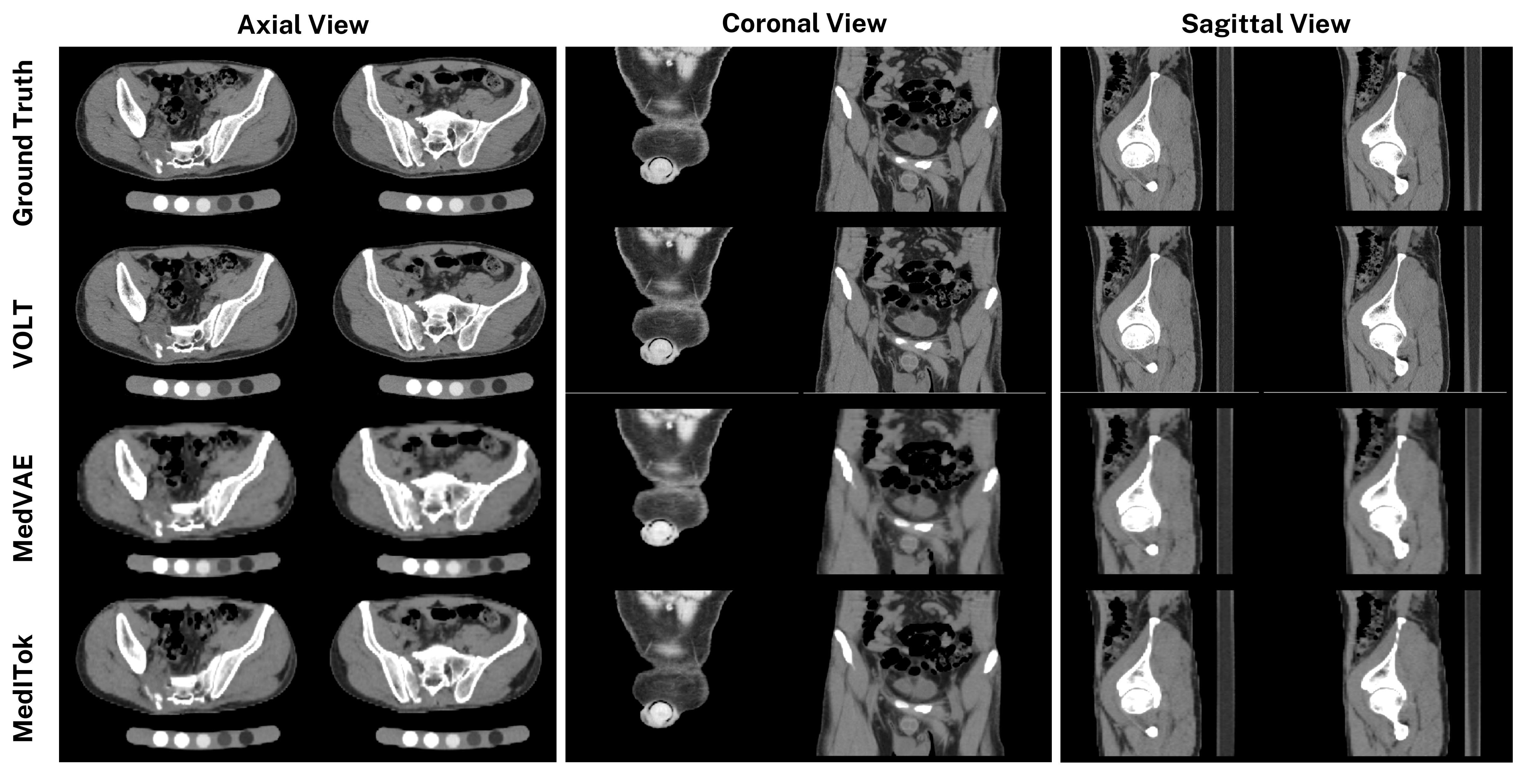}
    \caption{\textbf{Pelvis CT reconstruction} across axial, coronal, and sagittal planes.}
    \label{fig:PelvisCTSupp}
\end{figure}
}

\newcommand{\SpineCTSupp}{
\begin{figure}[t]
    \centering
    \includegraphics[width=\linewidth]{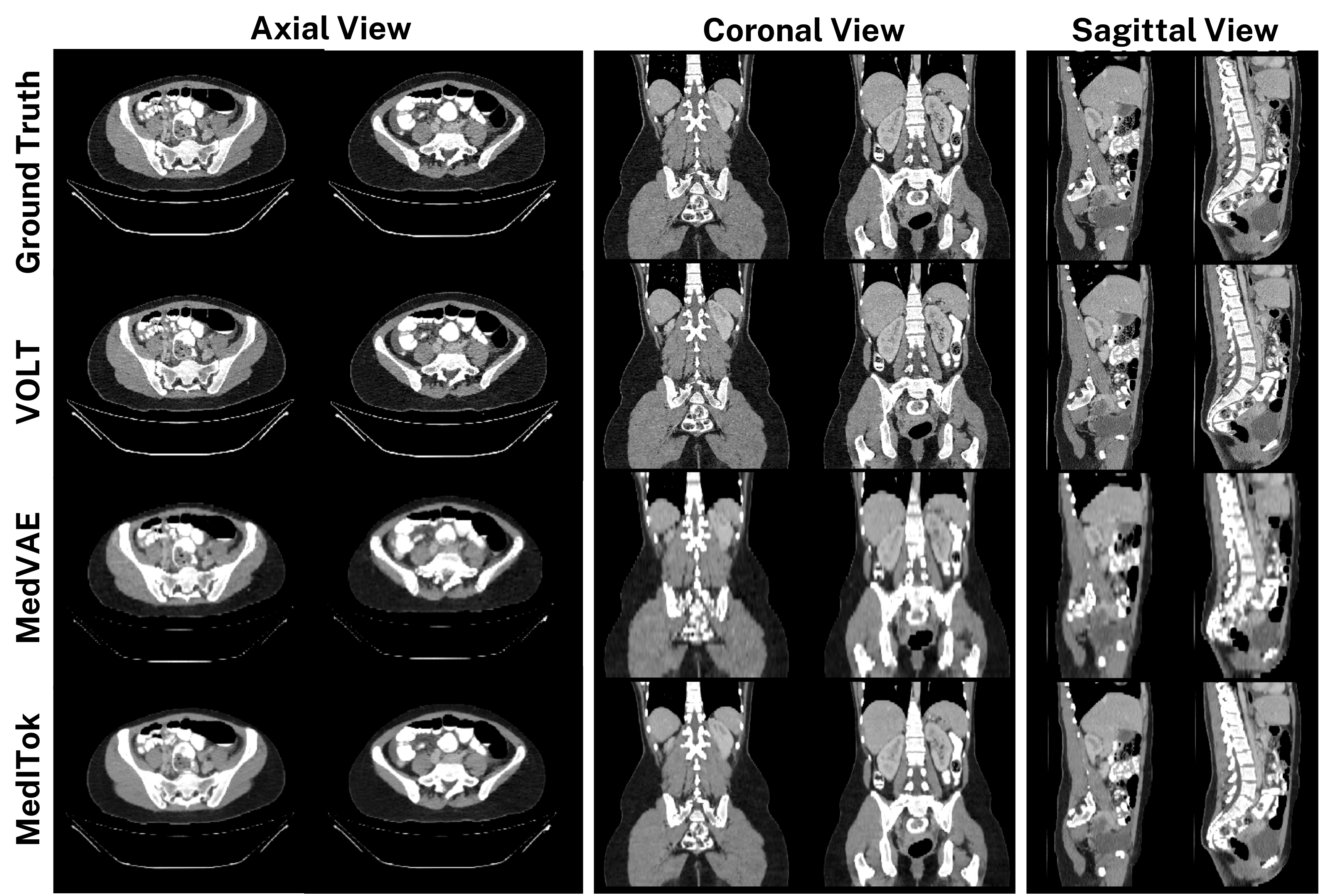}
    \caption{\textbf{Spine CT reconstruction} across axial, coronal, and sagittal planes.}
    \label{fig:SpineCTSupp}
\end{figure}
}

\newcommand{\OpenEndedVQA}{
\begin{figure}[t]
    \centering
    \includegraphics[width=0.99\linewidth]{assets/figures/open_ended_vqa_supp.pdf}
    \caption{\textbf{Open-ended VQA results.} \modelname{} generates clinically structured, reasoning-driven answers that match diagnostic conclusions and reflect deeper anatomical reasoning.}
    \label{fig:OpenEndedVQA}
    
\end{figure}
}

\begin{document}
\begin{abstract}

Medical foundation model (FM) development faces a critical trade-off between semantically aligned multimodal models constrained by paired data and scalable scan-only models with weaker clinical grounding, compounded by volumetric anisotropy and the scarcity of paired scan--text data. To bridge this gap, we introduce \modelname{}, {a 3D medical FM for high-fidelity volumetric tokenization trained through a two-stage report-free pretraining strategy.} Stage-1 learns robust through-plane priors through Depth Shuffle reconstruction and discretizes latents into compact codewords using the proposed Additive Binary Spherical Quantization (ABSQ) module.
Stage-2 aligns these representations with clinical semantics through patch-consistency matching and distillation from a frozen vision-language teacher {pretrained on scan–text pairs, without requiring paired reports for VOLT’s own training scans.} \modelname{} yields semantically structured representations that transfer effectively across segmentation, classification, visual question answering (VQA), report generation, and synthetic data generation. {Compared with MedVAE, VOLT improves volumetric reconstruction PSNR by 4.19 dB. Under matched downstream protocols with frozen visual encoders, VOLT improves BTCV Dice by 6.30 points, reduces HD95 by 2.47, increases closed-ended VQA accuracy by 1.47 percentage points, and improves report-generation BLEU by 1.65 points.}

\end{abstract}

\maketitle

\section{Introduction}

Foundation models (FMs) have shifted computer vision from task-specific architectures toward general-purpose pretrained backbones transferable across diverse tasks with minimal supervision. This progress spans ImageNet scale supervised pretraining~\citep{deng2009imagenet,krizhevsky2012imagenet}, transformer-based reconstruction~\citep{dosovitskiy2020image,he2022masked}, self-supervised contrastive and distillation learning~\citep{chen2020simple,he2020momentum,caron2021emerging}, multimodal image-text alignment~\citep{radford2021learning, kirillov2023segment} 

In medical imaging, however, this paradigm breaks down.
Unlike natural images, medical data are shaped by modality-specific acquisition physics (signal generation, encoding, reconstruction, etc.) and heterogeneous protocols. Key diagnostic cues are often subtle, sparse, and distributed across anisotropic 3D volumes (\eg{}, CT/MRI) rather than isolated 2D slices~\citep{litjens2017survey, jia2015single}. Moreover, large-scale 3D medical corpora are scarce, and paired scan-text datasets are even rarer and heavily domain-restricted. This creates a central tension for medical FMs: scan-text pretraining is clinically aligned but depends on scarce paired data, whereas scalable scan-only pretraining risks weak clinical grounding. 

Recent medical FM research follows two main directions: vision-language pretraining, which enables transferable multimodal embeddings and generalist assistants through contrastive alignment and instruction tuning~\citep{zhang2022contrastive, li2023llava}; and volumetric visual pretraining, where self-supervised learning, universal 3D architectures, and modality-agnostic tokenization aim to build scalable scan-native representations~\citep{zhou2019models, chen2019med3d, luo2023building, varma2025medvae, ma2025meditok}.
However, neither yields general-purpose representations that fully capture 3D clinical structure.
Existing FMs either (i) operate purely in 2D or treat 3D volumes as independent slices, losing volumetric context~\citep{liu2025revisiting}; (ii) rely on paired image-text supervision, limiting scalability to domains with abundant radiology reports~\citep{ryu2025vision, zhang2023biomedclip, wang2022medclip}; or (iii) use task-specific supervision rather than general-purpose pretraining~\citep{liu2025modality, chen2024chexagent}.
Moreover, existing medical tokenizers either lack autoregressive modeling~\citep{varma2025medvae} or operate only in 2D~\citep{ma2025meditok}, limiting their use as universal volumetric FMs.\looseness-1

To enable semantically structured 3D representation learning while {retaining the scalability of report-free pretraining}, we propose \modelname{}, which combines a novel \emph{codebook-free discrete} volumetric latent space with a two-stage pretraining scheme that separates \emph{3D anatomical/volumetric priors} from \emph{semantic organization}. This injects clinical semantics into {the VOLT backbone} via cross-model distillation, allowing the model to inherit the semantic geometry of vision-language models without large-scale radiology reports. In \textbf{Stage 1},
our \emph{Depth Shuffle} pretext task encourages volumetric consistency, while our ABSQ
regularizes the encoder to produce stable discrete volumetric tokens without an explicit codebook, yielding anatomically coherent, through-plane consistent 3D representations across heterogeneous scans. In \textbf{Stage 2}, clinical semantics are introduced {without reports paired with \modelnamenb{}’s own training scans} by aligning encoder representations with a frozen 3D vision teacher using patch-consistency and feature-distillation objectives. {Here, report-free pretraining refers to the absence of reports paired with VOLT’s own training scans; its training lineage still includes text supervision through the teacher.} We pretrain \modelnamenb{} on 73,648 3D volumes spanning multiple modalities and anatomical regions, demonstrating its general-purpose utility across segmentation, disease classification, VQA, report generation, and synthetic data generation. Our contributions are: 

\begin{itemize}[itemsep=0.1em, topsep=0.2em, parsep=2pt, partopsep=0pt, leftmargin=1.5em]

    \item We introduce \modelname{}, a 3D medical FM that learns discrete volumetric representations from {diverse CT/MRI datasets through report-free pretraining}.

    \item We propose \textit{Depth Shuffle}, a corruption strategy that preserves per-slice structure while perturbing inter-slice order, encouraging the encoder to capture through-plane organization, long-range depth dependencies, and global anatomical progression beyond standard patch-masking.

    \item We introduce \textit{Additive Binary Spherical Quantization (ABSQ)}, a stable high-capacity discrete bottleneck with additive residual refinement, and present {a report-free semantic injection strategy} via patch-level consistency matching and distillation from a frozen scan-text teacher, transferring clinical semantic priors without requiring paired volumes.

    \item We curate 73,648 high-quality 3D volumes spanning CT and MRI across diverse anatomical regions, and show that a single frozen \modelnamenb{} transfers across synthesis, segmentation, VQA, report generation, and classification, achieving state-of-the-art performance over prior tokenizers.

\end{itemize}

\section{Related Work}

\noindent\textbf{Medical Foundation Models:}
Medical FMs encompass 2D encoders and volumetric 3D backbones. In 2D
radiology, contrastive scan-text learning~\citep{zhang2022contrastive}
builds transferable embeddings, while GLoRIA~\citep{huang2021gloria} and
BioViL~\citep{boecking2022making} add local image-text alignment for
fine-grained pathology.
MedCLIP~\citep{wang2022medclip} uses unpaired data, and
BiomedCLIP~\citep{zhang2023biomedclip} scales to biomedical figure-caption
pairs. LLaVA-Med~\citep{li2023llava} and
CheXagent~\citep{chen2024chexagent} combine visual encoders with LLMs for
VQA and reasoning. These approaches strengthen semantic alignment but
largely operate on 2D images, limiting their ability to capture volumetric
context. For volumetric learning, Med3D~\citep{chen2019med3d}
pools 3D datasets, Models Genesis~\citep{zhou2019models} uses
restoration-based self-supervision, and UNETR~\citep{hatamizadeh2022unetr}
captures long-range context for segmentation. Spatially Adaptive Networks~\citep{luo2023building} handle modality heterogeneity, while E3D-GPT~\citep{lai2024e3d} supports multimodal reasoning. \modelnamenb learns native 3D representations from scan-only data via semantic distillation for visual and vision-language tasks. 

\noindent\textbf{Visual Tokenizers for Representation Learning and Generation:}
Visual tokenizers compress high-dimensional inputs into compact latent
representations for efficient modeling.
VQ-VAE~\citep{van2017neural} introduced discrete codebooks for
autoregressive modeling, and VQGAN~\citep{esser2021taming} improved fidelity
through perceptual and adversarial objectives. LDM~\citep{rombach2022high}
and MedDiffusion~\citep{wang20253d} use continuous latents for diffusion-based
synthesis. VideoGPT~\citep{yan2021videogpt} and Wan~\citep{wan2025wan}
adopt spatiotemporal tokenization, while
MotionAura~\citep{susladkar2024motionaura} combines VAE compression,
vector quantization, and masked token modeling. Beyond synthesis,
\modelnamenb learns discrete volumetric latents that preserve clinical
morphology while supporting multimodal
integration.\looseness-1 

\noindent\textbf{Visual Tokenizers in Medical Imaging:}
Latent compression enables efficient volumetric synthesis and image-to-image
translation~\citep{pinaya2022brain}. This is particularly useful for 3D
scans, where direct voxel-space modeling is computationally demanding.
MedITok~\citep{ma2025meditok} and
MedVAE~\citep{varma2025medvae} connect medical image synthesis and
interpretation, while LDAE~\citep{lozupone2025latent} and VQ-VAE-based
anomaly detection~\citep{pinaya2022unsupervised} demonstrate the value of
reconstruction-based pretraining. MedITok's 2D design limits volumetric
context, while spatial resizing in PUMIT~\citep{luo2023building} and MedVAE
can lose fine-grained clinical detail. \modelnamenb combines codebook-free
discrete tokenization with native-resolution volumetric processing for
both dense understanding and generation.\looseness-1

\section{Method}

\MethodologyStageOne

\noindent\textbf{\textit{Design Motivation.}} \modelnamenb{} targets three complementary failure modes of existing 3D medical tokenizers. \textbf{(L1)} \textit{Slice-continuity shortcuts:} high inter-slice correlation lets reconstruction-based models exploit local texture rather than global anatomical depth progression. \textbf{(L2)} \textit{Codebook fragility:} single-stage codebook or binary quantizers suffer collapse, assignment noise, or residual loss. \textbf{(L3)} \textit{Patch-level inconsistency:} patch-wise training yields locally accurate but globally incoherent latents lacking scan-level semantics. Each \modelnamenb{} component targets one failure mode: Depth Shuffle addresses \textbf{L1} by forcing through-plane reasoning from voxel content rather than positional continuity (\S\ref{sec:stage1}); ABSQ addresses \textbf{L2} via codebook-free additive binary residuals for coarse-to-fine discrete compression (\S\ref{sec:stage1}); and Stage-2 patch-consistency matching with semantic distillation addresses \textbf{L3} by aligning within-volume patches and distilling clinical organization from a frozen teacher (\S\ref{sec:stage2}). 

\noindent \textbf{\textit{Overview}.} Given a 3D medical volume $x \in \mathbb{R}^{D \times H \times W}$,
\modelnamenb{} learns a compact, discrete representation $\hat{z}$ resolving \textbf{L1}--\textbf{L3} without paired scan-text supervision. It comprises a 3D encoder ($E_{\theta}$), a codebook-free discrete bottleneck (ABSQ; $Q_{\Delta}$), and a 3D decoder ($D_{\phi}$). The encoder extracts a continuous latent $z = E_{\theta}(x)$; ABSQ discretizes it as $\hat{z} = Q_{\Delta}(z)$; and the decoder reconstructs $\hat{x} = D_{\phi}(\hat{z})$. Training proceeds in two stages: \textbf{Stage-1} learns depth-aware volumetric representations with discrete tokenization; \textbf{Stage-2} refines the latent space via patch-consistent semantic distillation. 

\subsection{Stage 1: Through-Plane Shuffle Pretraining} \label{sec:stage1}
The objective of this stage is to equip \modelnamenb{} with depth-aware 3D representations. As shown in Figure~(\ref{fig:MethodologyStageOne}), Stage-1 trains \modelnamenb{}
on 3D CT/MRI to jointly learn volumetric reconstruction and a depth-aware pretext task for through-plane semantics. An input volume $x$ undergoes Depth Shuffle corruption to produce $\tilde{x}$, which is encoded by 3D encoder $E_{\theta}$. The resulting latent $z$ supports two branches: reconstruction and shuffled depth-index prediction. Before decoding, $z$ is discretized by the proposed ABSQ module, producing a tokenizer-like discrete latent space for later stages. 

\textbf{Depth Shuffle pretraining objective:}
Masking objectives (\eg, MIM)~\citep{chen2023masked, prakash2026pyramidal} reconstruct missing patches from visible context, but in 3D CT/MRI often (i) favor local interpolation over global anatomy and (ii) provide no supervision for through-plane order. Our Depth Shuffle instead preserves voxel content while permuting slices along depth, producing locally plausible yet globally inconsistent volumes. Recovering slice placement and anatomical progression requires inter-slice volumetric reasoning beyond local texture matching.
We supervise this with an index prediction head on $E_{\theta}$ using cross-entropy: $\mathcal{L}_{\text{shuffle}} = \mathrm{CE}(\hat{\pi}, \pi)$,
where $\hat{\pi}$ and $\pi$ denote predicted and ground-truth shuffled indices. 

\MethodologyStageTwo
\textbf{3D encoder-decoder backbone:} To learn rich, stable volumetric representations, we insert the ABSQ module between $E_{\theta}$ and $D_{\phi}$ to discretize continuous latents (backbone and initialization details in Appendix). 

\textbf{Additive Binary Spherical Quantization (ABSQ):}  $E_{\theta}$ outputs continuous latent $z$, which ABSQ (Figure~\ref{fig:MethodologyStageOne}) maps to a discrete manifold via $N$ progressive quantization stages, each capturing residual information missed by prior stages. Concretely, we initialize the remainder $r_0\!=\!z$. At stage $i$, a Binary Spherical Quantization (BSQ) block produces quantized component $q_i$, and the remainder is updated by subtracting $q_i$ with a stop-gradient, so each stage learns residuals only:
$q_i\!:=\!\mathrm{BSQ}(r_i), \quad
r_{i+1}\!=\!r_i-\mathrm{sg}(q_i), \quad
\hat{z}\!=\!\sum_{i=0}^{N-1}q_i,$
where $sg(.)$ denotes stop-gradient. This yields a high-capacity discrete bottleneck without a large learned codebook. ABSQ is trained by summing losses across all BSQ blocks:
$\mathcal{L}_{\mathrm{ABSQ}}\!=\!\sum_{i=0}^{N-1}\mathcal{L}^{(i)}_{\mathrm{BSQ}}.$
This encourages quantization-consistent, well-utilized codes across the batch, preventing codebook collapse. 

\textbf{Binary Spherical Quantization (BSQ):} Following~\citep{zhao2024image}, each BSQ block (Figure~\ref{fig:MethodologyStageOne}) applies a learnable projection, normalizes features onto a unit hypersphere, and binarizes them to $\{+1,-1\}^d$. A straight-through estimator preserves gradient flow through the non-differentiable sign operation, producing compact discrete codes, while a final projection restores decoder latent dimensionality. Each BSQ block is trained with a commitment loss that stabilizes code assignments via MSE between the pre-quantized spherical vector and its binarized target, and an entropy regularization term that prevents collapse by encouraging balanced bit usage across the batch: for $q\in\{+1,-1\}^d$, define $p_k\!=\!\mathbb{P}(q_k=+1)$ and $H_k\!=\!-p_k\log p_k-(1-p_k)\log(1-p_k)$, then maximize $H\!=\!\frac{1}{d}\sum_{k\!=\!1}^d H_k$ (driving $p_k\approx 0.5$) to increase effective code capacity. The BSQ loss is $\mathcal{L}_{\mathrm{BSQ}}\!=\!\mathcal{L}_{\mathrm{ent}}+\mathcal{L}_{\mathrm{commit}}$. 

\textbf{Stage-1 objective:} We decode the quantized latent $\hat{z}$ to reconstruct $x$ using voxel-wise, structural, and perceptual losses: 
$\mathcal{L}_{\mathrm{rec}} \!=\!
\lVert x-\hat{x}\rVert_{1}
+\bigl(1-\mathrm{SSIM}(x,\hat{x})\bigr)
+\mathrm{LPIPS}(x,\hat{x}).$
The full objective is
\begin{equation}
\mathcal{L}_{\text{stage-1}} \!=\! \mathcal{L}_{\mathrm{rec}} + \alpha \mathcal{L}_{\mathrm{shuffle}} + \beta \mathcal{L}_{\mathrm{ABSQ}}.
\end{equation}
Together, Depth Shuffle encourages $E_{\theta}$ to capture through-plane semantics, while ABSQ discretizes them into a compact latent space for later stages. 

\subsection{Stage 2: Cross-Patch Semantic Refinement} \label{sec:stage2}

Patch-wise volumetric autoencoders can reconstruct patches accurately yet still produce visible block/seam artifacts when stitching full volumes~\citep{pedersen2022h2g, tsoli2019patch}, since reconstruction alone does not enforce shared global style factors across same-scan patches, such as MR bias-field shading, scanner-dependent contrast, or noise statistics, allowing patch-level drift. Moreover, scan-only pretraining, even with strong structural objectives, may learn features less aligned with clinical semantics than scan-text-supervised representations. Stage-2 tackles both issues by reshaping the Stage-1 latent space to be (i) consistent across patches from the same volume and (ii) semantically aligned with a scan-text embedding space, without paired training reports. 

As shown in Figure~\ref{fig:MethodologyStageTwo}, Stage-2 starts from the Stage-1 checkpoint and retains the same pipeline. To preserve the volumetric geometry learned in Stage-1 while enabling efficient adaptation, we freeze the encoder-decoder and insert LoRA adapters into both modules, training only the LoRA parameters and ABSQ module. In parallel, we use a pretrained frozen M3D-CLIP~\citep{bai2024m3d} (Vision Encoder) as a semantic teacher which is trained on CT, MRI and PET modalities. This setup allows us to inject semantics through distillation while avoiding catastrophic drift.\looseness-1 

Training uses local 3D patch triplets. From the same volume $X$, we sample an anchor patch $x_{in}$ and a positive patch $x_{+ve}$ at different locations. From another randomly selected volume $Y$, we sample a negative patch $y_{-ve}$. All three patches are passed through the same LoRA-adapted frozen encoder followed by ABSQ, producing
$z_{\mathrm{in}} \!=\! Q_{\Delta}\!\big(E_{\theta}(x_{\mathrm{in}})\big), \quad
z_{+ve} \!=\! Q_{\Delta}\!\big(E_{\theta}(x_{+ve})\big), \quad
z_{-ve} \!=\! Q_{\Delta}\!\big(E_{\theta}(y_{-ve})\big).$ {Positive pairs are defined by shared scan membership and may contain different organs, tissues, or background. This choice is motivated by their shared acquisition context and scan-specific appearance, with the aim of encouraging scan-level consistency during patch-wise training. Same-scan membership does not imply anatomical correspondence.}\looseness-1 

To impose semantic organization, we feed the anchor patch $x_{in}$ into the
frozen M3D-CLIP vision teacher to obtain a dense semantic feature map
$\mathbf{z}_s$, and extract the pre-quantized encoder feature $\mathbf{z}_e$
from $E_\theta$. A lightweight $1{\times}1{\times}1$ projector $\pi_\phi$
maps $\mathbf{z}_e$ to the teacher's channel dimension and trilinear
resampling aligns it to the teacher's spatial grid, yielding a one-to-one
token correspondence $u \in \Omega$. At each token, we form categorical
distributions via a softmax along the channel axis with temperature
$\tau{=}2.0$, $p_s^{(u)} = \mathrm{softmax}(\mathbf{z}_s^{(u)}/\tau)$ and
$p_e^{(u)} = \mathrm{softmax}(\tilde{\mathbf{z}}_e^{(u)}/\tau)$, and apply
token-wise KL distillation under a stop-gradient on the teacher:
$\mathcal{L}_{\mathrm{semantic}} = \tau^{2}\,\mathbb{E}_{x_{in}}\!\big[\frac{1}{|\Omega|}\sum_{u\in\Omega}\mathrm{KL}(p_s^{(u)} \,\|\, p_e^{(u)})\big]$.
Intuitively, this distills the semantic geometry learned through scan-text
pretraining into our scan-only encoder, encouraging clinically similar
representations to remain close in latent space.\looseness-1 

Alongside semantic alignment, we apply a Patch Consistency Matching (PCM) loss, $\mathcal{L}_{\text{PCM}} = \ell_{\text{InfoNCE}}(z_{\text{in}}, z_{\text{+ve}}, z_{\text{-ve}})$, on the triplet embeddings to encourage same-volume similarity and cross-volume separability. {PCM encourages same-scan similarity relative to cross-scan negatives and is optimized jointly with reconstruction and semantic distillation. After quantization and decoding, the reconstructed anchor patch $\hat{x}_{\text{in}}$ is supervised with the Stage-1 reconstruction loss $\mathcal{L}_{\text{rec}}$, requiring its local voxel content to remain recoverable. Spatially aligned teacher distillation additionally provides token-level supervision from the same anchor patch. These patch-specific objectives encourage retention of local anatomical information alongside the cross-patch consistency encouraged by PCM.} The Stage-2 objective is\looseness-1 
\begin{equation}
    \mathcal{L}_{\text{Stage-2}} = \mathcal{L}_{\text{rec}} + \alpha \mathcal{L}_{\text{semantic}} + \beta \mathcal{L}_{\text{ABSQ}} + \gamma \mathcal{L}_{\text{PCM}}.
\end{equation}

\section{Experimental Results}

Details of the pretraining corpora, downstream tasks and datasets, and implementation details are provided in Appendix~\ref{sec:pc}, Appendix~\ref{sec:dc}, and Appendix~\ref{sec:impl} respectively.

\subsection{Quantitative Results}
\label{sec:quant_results}

\TableReconstruction
\textbf{3D Reconstruction:}
{Table~\ref{tab:TableReconstruction} compares complete reconstruction systems with different backbones and initialization schemes.} VQ-VAE~\citep{razavi2019generating}, designed for natural images, performs worst, highlighting the need for medical pretraining. PUMIT-3D~\citep{luo2023building} improves with medical data but struggles with global coherence. MedVAE-3D~\citep{varma2025medvae} achieves the highest PSNR ($30.88$), while MedITok-2D~\citep{ma2025meditok} leads perceptually (SSIM $89.02$, LPIPS $11.56$) but suffers inter-slice inconsistencies. \modelnamenb{} achieves the best overall mean performance, while also exhibiting the lowest variability across runs, indicating that its reconstruction advantage is consistent rather than driven by a favorable single estimate. Stage-1 already surpasses all baselines, while Stage-2 improves PSNR by $+4.19$ over MedVAE-3D and SSIM/LPIPS by $+5.54/-3.75$ over MedITok-2D. We therefore select MedVAE and MedITok, the top baselines from
Table~\ref{tab:TableReconstruction}, for downstream evaluation against \modelnamenb{} to assess representation generalization across diverse tasks. Inference time in Table~\ref{tab:TableReconstruction} is measured for $512 \times 512 \times 512$ patches using a single A100 GPU under identical settings. 

\noindent \textbf{3D Synthetic Data Generation:} We evaluate learned codes as tokenizers for semantic-aware 3D CT synthesis on BTCV using diffusion models (TRACE~\citep{shao2025trace}, BTB3D~\citep{hamamci2025better}), an autoregressive model (MAGViT-V2~\citep{luo2024open}), and a flow-matching model (VicTr~\citep{susladkar2025victr}), while fixing architectures, training schedules, and sampling. We vary only the tokenizer (MedITok-2D, MedVAE-3D, \modelnamenb{}).
\TableSegmentation
As shown in Table~\ref{tab:TableSyntheticDataGeneration}, \modelnamenb{} consistently performs best across all priors: mFVD drops of 400→312, 322→277, 302→222, and 278→219 for TRACE, BTB3D, MAGViT-V2, and VicTr, respectively. Compared with MedITok-2D and MedVAE-3D, the latter benefits from true 3D tokenization over slice-stacked designs but still trails VOLT.\looseness-1 

\TableSyntheticDataGeneration

\noindent\textbf{3D Segmentation.}
{%
We evaluate whether VOLT's frozen representations preserve the spatial
detail needed for anatomical delineation across modalities.
BTCV evaluates abdominal CT segmentation, and UKBOB extends the evaluation
to whole-body MRI from UK Biobank, a data source outside VOLT's pretraining
corpus. We use the provided 80/20 training and validation split for UKBOB.
On each dataset, we freeze the VOLT, MedVAE-3D, and MedITok-2D encoders
and train the same segmentation decoder architecture with matched data
splits and optimization schedules.
As shown in Table~\ref{tab:TableSegmentation}, VOLT improves BTCV Dice by
6.30 points over MedVAE-3D and 8.55 points over MedITok-2D. On UKBOB,
the corresponding gains are 8.76 and 11.79 points. VOLT also reduces
HD95 by 2.47--3.15 on BTCV and 8.19--10.15 on UKBOB relative to these
two baselines. For context, the published fully supervised nnFormer
result on BTCV is 84.57 Dice and 25.32 HD95. With a frozen encoder,
VOLT achieves 84.87 Dice and 20.02 HD95.%
}

\TablesVQAReport
\noindent \textbf{3D Close-ended Visual Question Answering:} {Table~\ref{tab:TablesVQAReport} reports M3D-VQA accuracy across five question categories: plane, phase, organ, abnormality, and location. Under the matched frozen-encoder protocol with MedGemma-1.5~\citep{sellergren2025medgemma}, VOLT achieves a reported mean accuracy of 81.39\%, compared with 79.92\% for MedVAE, an absolute improvement of 1.47 percentage points. VOLT achieves the highest accuracy on phase, organ, abnormality, and location among the evaluated methods. Complete-system results are reported separately for context and are not used to isolate the contribution of the visual encoder.} 

\noindent \textbf{Radiology Report Generation:}
{Table~\ref{tab:TablesVQAReport} reports results on M3D-Cap. Within the matched tokenizer comparison, VOLT, MedVAE, and MedITok use frozen visual encoders with the same MedGemma-1.5 backbone and LoRA training recipe. MedVAE is the strongest prior baseline across all four reported generation metrics. VOLT achieves 38.54 BLEU, 43.17 ROUGE, 40.12 METEOR, and 89.09 BERTScore, corresponding to absolute improvements over MedVAE of 1.65, 0.14, 0.83, and 0.46 points, respectively. These improvements are consistent across the reported metrics, although the ROUGE and BERTScore margins are modest. RadFM, M3D-LaMed, and Med3DVLM are included as complete-system references; differences from these systems do not isolate the effect of the visual representation.} 

\ModelAccuracyTable
\textbf{Classification}
We evaluate the representation quality on the dataset CirrMRI600+~\citep{jha2025large} by performing binary classification of 3D liver volumes into healthy and cirrhotic categories. For a fair comparison, we freeze the backbone for all methods and train only a linear classification head on top of the extracted features. As shown in Table~\ref{tab:model_accuracy}, \modelnamenb{} achieves the highest classification accuracy among the evaluated methods, suggesting that it learns more discriminative representations.

\subsection{Qualitative Results}

\ReconstructionMainPaper
\SyntheticDataMainPaper

\noindent \textbf{3D Reconstruction:} Qualitative results (Fig.~\ref{fig:ReconstructionMainPaper}) show that \modelnamenb{} preserves global anatomical structure and fine-grained intensity detail across diverse anatomies (Abdominal-CT, Brain-MRI, Spine-CT, Chest-CT, Heart-MRI, Pelvis-CT). Reconstructions closely match ground-truth in organ shape, tissue contrast, and boundary sharpness, with MRI cases retaining coherent contrast without texture distortion or intensity drift. Consistent performance across anatomically and acquisitionally diverse scans suggests that \modelnamenb{} learns reusable volumetric anatomical priors rather than overfitting to a single organ or modality, a key requirement for a general-purpose 3D medical FM. Additional comparisons across baselines and anatomical planes (axial/coronal/sagittal) are provided in Appendix~\ref{supp:additional_qual}, and clinical validation of reconstructed volumes by two radiologists is reported in Appendix~\ref{supp:clinical_validation}. 

\noindent  \textbf{3D Synthetic Data Generation:} Fig.~\ref{fig:SyntheticDataMainPaper} compares mask-conditioned 3D CT synthesis, with the top row showing input masks and subsequent rows showing generated volumes from MedITok, MedVAE, and \modelnamenb{} under identical conditioning. MedITok leaks generation outside masked regions, causing surrounding texture and intensity drift. MedVAE better preserves background but produces blurred, under-conditioned content inside masks with less crisp boundaries. \modelnamenb{} best matches intended behavior: generated anatomy adheres closely to mask locations while unmasked context remains stable. This manifests as (i) tighter alignment to conditional shapes, (ii) cleaner organ interfaces with fewer boundary drifts, and (iii) fewer global style shifts, indicating more controllable and volumetrically consistent conditioning for downstream priors. 

\SegmentationMainPaper

\noindent \textbf{3D Segmentation:} As shown in Fig.~\ref{fig:SegmentationMainPaper}, on BTCV, \modelnamenb{} predictions match GT more closely in region completeness and boundary sharpness. UNITER exhibits noticeable label noise and fragmentation around central vessels and soft tissue, with occasional spillover into surrounding tissue. MedITok produces cleaner regions but retains small boundary offsets at organ interfaces. MedVAE captures major organs well yet shows localized over/under-segmentation near the liver and vessel regions. In contrast, \modelnamenb{} yields more coherent masks with smoother, anatomically plausible contours and fewer spurious islands; particularly around closely packed structures. 

\noindent \textbf{3D Visual Question Answering (Closed-ended):} Figure~\ref{fig:VqaAndReportGenMainPaper}(a) presents qualitative closed-ended VQA examples from M3DVQA, where the model must answer MCQs that require (i) recognizing pathology presence/absence and (ii) identifying acquisition/contrast phase from volumetric CT context. Across the shown cases, our model’s predictions exactly match the ground-truth answers, correctly identifying no RCA stenosis in the cardiac CTA example, and correctly predicting the portal venous phase in two separate phase-recognition questions (one asking the phase where the abnormality is visible, and one asking the scan phase directly). Qualitatively, these examples highlight that the learned 3D representation retains both fine diagnostic cues and global contextual cues. 

\noindent \textbf{3D Report Generation:} Figure~\ref{fig:VqaAndReportGenMainPaper}(b) shows qualitative report generation examples, where \modelnamenb{} produces clinically structured text consistent across presentation, discussion, and findings. In the first case, the report correctly localizes the lesion to the left cardiophrenic angle with a concrete size estimate and discriminative negative descriptors. In the second, it captures a complex vascular finding with correct laterality and extent. Overall, \modelnamenb{} generates coherent long-form reports that capture key findings and clinically relevant negatives.

\subsection{Ablation Studies}

Table~\ref{tab:TableAblationMainPaper} validates the key design choices in \modelnamenb{}, grouped by (i) the Stage-1 corruption objective, (ii) the contribution of Stage-2, (iii) the vector quantizer, and (iv) the additive remainder mechanism. {Within the quantizer block, all settings except the quantizer are held fixed.}

\VqaAndReportGenMainPaper

\TableAblationMainPaper
\noindent \textbf{Importance of Stage-1 Depth Shuffle:} When Stage-1 is trained with generic augmentations instead, performance drops sharply. Augmentations alter appearance but do not create an explicit supervisory challenge tied to through-plane anatomy ordering, so the encoder learns weaker volumetric organization. Additionally, replacing our Depth Shuffle with MIM reduces performance. This proves masking does not explicitly pressure the encoder to encode through-plane ordering and long-range volumetric structure.

\noindent \textbf{Importance of Stage-2 pretraining:} To isolate Stage-2's effect, we applied the Stage-2 pipeline to an MIM-trained Stage-1 model. Even without Depth Shuffle, Stage-2 improves reconstruction, confirming its effectiveness. The full model (Depth Shuffle + Stage-2) remains best, showing complementary gains: Depth Shuffle strengthens volumetric priors while Stage-2 refines the representation.\looseness-1

\noindent \textbf{Vector quantizer ablation:}
{We replace ABSQ with alternative quantizers while keeping the backbone, WAN2.2 initialization, ×16 compression along each dimension, training data, and both training stages fixed. Within this fixed configuration, ABSQ improves PSNR by 4.76 dB over VQ. The VQ variant already achieves higher SSIM and lower LPIPS than MedVAE-3D (91.08 vs. 87.67 and 10.43 vs. 12.33, respectively), indicating that these cross-system advantages are not solely attributable to ABSQ.} Classic VQ performs worst, as hard codebook assignments introduce quantization noise. BSQ improves stability through codebook-free binarization but remains capacity-limited for high-fidelity 3D volumes. RVQ achieves the best PSNR/SSIM among alternatives but worse LPIPS than BSQ, suggesting that multi-stage codebook quantization preserves average intensity while causing perceptual artifacts (\eg, texture/edge distortions). More broadly, codebook-based methods require parametric lookup tables and are susceptible to collapse under distributional shift, whereas codebook-free methods (BSQ, ABSQ) avoid these failure modes and scale better to 3D medical data. 

\DownstreamAblation

\begin{table}[tbp]
\centering
\caption{\textbf{Effect of the M3D-CLIP feature layer.} $L$ is the total number of teacher blocks.}
\label{tab:teacher_layer}
\VOLTTableStyle
\begin{tabular*}{\linewidth}{@{\extracolsep{\fill}}lrrr@{}}
\toprule
\textbf{Teacher layer} & \textbf{PSNR} $\uparrow$ & \shortstack{\textbf{BTCV}\\\textbf{Dice} $\uparrow$} & \shortstack{\textbf{BTCV}\\\textbf{HD95} $\downarrow$} \\
\midrule
Block $L/4$ & 32.67 & 81.11 & 25.53 \\
Block $L/2$ & 33.52 & 83.19 & 21.27 \\
Block $3L/4$ & 29.56 & 79.28 & 26.77 \\
Final block $L$ & \textbf{35.07} & \textbf{84.87} & \textbf{20.02} \\
\bottomrule
\end{tabular*}
\end{table}

\noindent\textbf{Downstream Component Ablations:} The reconstruction experiments evaluate how the proposed components affect volumetric fidelity, but do not directly determine whether these components improve the transferability of the learned representation. We therefore conduct component-wise downstream ablations on BTCV
segmentation, CirrMRI600+ classification, and closed-ended M3D-VQA. For each downstream task, the pretrained visual encoder is frozen. All variants use the same patient-level data split, preprocessing, task-specific downstream architecture and hyperparameters such as learning rate, batch size, etc.
As shown in Table~\ref{tab:DownstreamAblation}, the complete \modelnamenb{} performs best on every downstream metric. Relative to Stage-1 alone, Stage-2 improves BTCV Dice by $4.63$ points, reduces HD95 by $5.09$, and improves classification and VQA accuracy by
$5.06$ and $4.38$ points, respectively. Stage-2 without semantic distillation recovers part of this improvement,
but remains below the complete model. Removing PCM, or Depth Shuffle degrades every
downstream task, showing that cross-patch consistency, and through-plane pretraining make complementary contributions.
Replacing ABSQ with a single-stage BSQ bottleneck also consistently reduces transfer performance. These results demonstrate that the proposed components improve the
transferability of the learned volumetric representation in addition to its reconstruction fidelity.

\noindent \textbf{Importance of additive remainder:} Additive residual refinement significantly improves lookup-free discretization by reducing quantization distortion relative to a single-shot bottleneck. This also explains BSQ’s weaker standalone performance. Within ABSQ, additive residual capacity substantially improves BSQ by preserving fine anatomical boundaries and perceptual quality. 

\textbf{{Teacher layer ablation.}}
{
We vary the M3D-CLIP feature layer used for semantic distillation while fixing the projector architecture, loss weights, training budget, and downstream evaluation protocol. BTCV Dice varies by 5.59 points across layers (Table~\ref{tab:teacher_layer}). We use the final block in VOLT because it achieves the best reconstruction and segmentation results across the evaluated layers.
}

\section{Conclusion}

We introduce \modelname{}, a 3D foundation model that learns reusable, clinically meaningful discrete volumetric representations from scan-only medical data. \modelnamenb{}'s latent space preserves through-plane anatomical structure, maintains global patch coherence, and aligns volumes with clinical concepts without paired scan-text supervision in \modelnamenb{}'s training dataset. These frozen features support accurate boundary-aware segmentation, coherent token sequences for controllable 3D synthesis, and semantics that language models can reliably decode for volumetric VQA. Overall, our results show that semantically structured 3D medical representations can be learned from diverse scan-only data, providing a practical foundation for volumetric generation and vision-language applications.

\FloatBarrier
\begingroup
\small
\bibliographystyle{plainnat}
\bibliography{main}
\endgroup

\singlecolumn
\appendix
\clearpage
\begin{center}
    {\LARGE \textbf{Appendix}}\\[0.5em]
\end{center}

\PretrainingDatasetsSunburst

\section{Pretraining Corpus}
\label{sec:pc}
To pre-train \modelnamenb, we construct a large-scale curated corpus by aggregating publicly available 3D CT and MRI datasets spanning multiple anatomies, pathologies, and acquisition protocols. The goal is to expose the model to diverse real-world heterogeneity, including scanner/protocol differences, reconstruction settings, contrast usage, field-of-view, anisotropic spacing, and dataset-specific conventions, so that learned representations transfer robustly across downstream institutions and tasks. The curated corpus contains 73,648 3D volumes, split into 80\% training and 20\% validation volumes. All train, validation, and test splits were constructed with strict patient-level separation, ensuring that volumes from the same patient never appeared in more than one split and preventing data leakage across all reported experiments.

\subsection{Diversity and Anatomical Coverage}
Rather than focusing on a single anatomy, our pre-training corpus spans a broad range of body regions, including the \textit{abdomen}, \textit{thorax/chest}, \textit{whole body}, \textit{brain}, \textit{pelvis}, \textit{heart}, and \textit{spine}. This anatomical diversity exposes the model to substantial inter-organ and inter-protocol variability (\eg{}  differences in field-of-view, contrast usage, reconstruction characteristics, and spatial resolution), which is critical for learning transferable 3D representations.

Fig.~\ref{fig:pretraining_and_anatomical_area} provides an at-a-glance summary of the curated pre-training corpus, showing the hierarchical composition by \textit{anatomical area} $\rightarrow$ \textit{modality} $\rightarrow$ \textit{dataset source}, along with the number of 3D volumes contributed by each dataset (totaling 73,648 volumes). The corpus is assembled from 25 publicly released datasets~\citep{mendrik2015mrbrains, li2024abdomenatlas, antonelli2022medical, ma2021abdomenct, sekuboyina2021verse, chen2024bimcv, ji2022amos, mehta2022qu, heller2023kits21, kazerooni2024brats, liu2021deep, hamamci2024foundation, jha2025large, bilic2023liver, zhuang2019evaluation, wasserthal2023totalsegmentator}. In addition to highlighting the breadth across CT and MRI, the sunburst visualization makes the long-tail nature of medical data explicit: large-scale sources (e.g., chest CT collections) coexist with smaller, anatomy-specific datasets, together yielding a clinically heterogeneous training distribution. Fig.~\ref{fig:PretrainingDatasets_train_val_splits} (a) further reports the distribution of samples across anatomical areas separately for the training and validation splits. Finally, Fig.~\ref{fig:PretrainingDatasets_word_cloud} (b) provides a qualitative view of the anatomical breadth by summarizing frequently occurring organ and region-level terms (\eg liver, spleen, pancreas, mediastinum, etc.), reflecting the multi-organ and multi-region nature of the curated pre-training data.
\PretrainingDatasetsTrainValAndWordCloud

\subsection{Dataset Heterogeneity} As shown in Fig.~\ref{fig:VoxelSpacing}, the curated pre-training corpus exhibits substantial variability in voxel spacing, \ie{} the physical distance represented by each voxel along the three spatial axes of a 3D scan. This quantity determines the effective spatial resolution of the volume and directly affects how anatomical structures are sampled and represented. The figure shows that the in-plane spacings (dx, dy) are relatively concentrated, whereas the through-plane spacing (dz) spans a much broader range on a logarithmic scale. This indicates that the co rpus contains both near-isotropic high-resolution volumes and thick-slice acquisitions, reflecting the diversity of scanners, reconstruction settings, anatomical coverage, and imaging protocols encountered in real clinical data. Such heterogeneity is particularly important for pre-training a 3D medical foundation model: exposure to varying spatial resolutions and slice thicknesses encourages the model to learn representations that are less tied to a single acquisition regime and more robust across downstream datasets and tasks.\looseness-1

\section{Downstream Tasks \& Datasets}
\label{sec:dc}

{
We evaluate \modelnamenb{} on reconstruction and five downstream tasks
using CT and MRI datasets. All data partitions follow patient-level
separation.

\paragraph{Reconstruction.}
We evaluate reconstruction quality on the held-out validation split of
our curated pretraining corpus. This partition contains 20\% of the
73,648 volumes and covers multiple anatomical regions and both CT and
MRI modalities.\looseness-1

\paragraph{Volumetric segmentation and synthetic data generation.}
We use BTCV~\citep{landman2015miccai}, an abdominal CT dataset, for
volumetric segmentation and segmentation-mask-conditioned 3D CT
generation. To evaluate segmentation across modalities, we additionally
use UKBOB, a whole-body MRI segmentation dataset derived from UK Biobank.
UKBOB is outside \modelnamenb{}'s pretraining corpus. We use its provided
80/20 training--validation split.

\paragraph{Visual question answering and report generation.}
We use M3D-VQA~\citep{bai2024m3d} for closed-ended and open-ended 3D
visual question answering. Its questions cover five categories:
plane, phase, organ, abnormality, and location.
For radiology report generation, we use the paired volumetric
scan--text dataset M3D-Cap~\citep{bai2024m3d}.

\paragraph{Liver disease classification.}
We use CirrMRI600+~\citep{jha2025large}, a liver MRI dataset, for binary
classification of 3D volumes into healthy and cirrhotic categories.
}

\section{Implementation Details}
\label{sec:impl}

\noindent \textbf{Framework and distributed training:}
All experiments are implemented in \textsc{PyTorch} and trained with \texttt{DistributedDataParallel} (DDP) \VoxelSpacing  for synchronous multi-GPU optimization.  Unless otherwise specified, we use mixed-precision training and standard gradient clipping  when needed for stability. Stage-1 and Stage-2 pretraining are conducted on $4\times 8$ NVIDIA A100 GPUs (80\,GB each; 32 GPUs total). Downstream segmentation uses $8\times$A100 GPUs, while VQA, report generation, and synthesis are trained on $3\times 8$ A100 GPUs (24 GPUs total).

\noindent \textbf{Backbone initialization and volumetric adaptation:}
We initialize the encoder and decoder backbones from WAN2.2 VAE~\citep{wan2025wan}, which employs an overall compression of $\times 16$ in-plane and $\times 8$ along the temporal/depth axis. To better accommodate 3D medical volumes with higher through-plane redundancy, we extend this backbone by adding one additional downsampling and upsampling convolutional block in the depth pathway, resulting in a uniform compression factor of $\times 16$ along both spatial (H$\times$W) and depth (D) dimensions.

\noindent \textbf{Volumetric patch-based training:}
To enable efficient training on high-resolution scans under memory constraints, we adopt patch-based volumetric training. For any volume with in-plane resolution exceeding $300\times 300$, we randomly crop a sub-volume of size $256\times 256\times 32$ (H$\times$W$\times$D) and apply the corresponding objectives on the cropped region. For smaller volumes, we use center cropping or padding to match the training resolution. All methods are trained with the same patching strategy whenever applicable to ensure fair comparison.

\noindent \textbf{Stage-1 optimization:}
Stage-1 is trained with per-GPU batch size 3 and gradient accumulation 4, yielding an effective batch size of 384. We optimize with AdamW using an initial learning rate of $1\times10^{-4}$ and a cosine annealing schedule. Stage~I is trained for {4000} optimization steps. We set $\alpha \!=\! 2.2$ and $\beta \!=\! 1.5$ empirically.

\noindent \textbf{Stage-2 optimization:}
Stage-2 initializes from the Stage~I checkpoint and inserts LoRA modules into the VAE encoder and decoder with rank $r{=}64$. We train with per-GPU batch size 2 and gradient accumulation 2 (effective batch size 128). Optimization uses AdamW with initial learning rate $1\times10^{-5}$ and cosine annealing scheduling. Unless stated otherwise, only LoRA parameters are updated during Stage~II while the remaining backbone weights remain fixed. We set $\alpha=1.8$, $\beta=0.6$, and $\gamma=1.5$ empirically.

\noindent \textbf{Downstream tasks and fair baseline protocols:} Our controlled tokenizer comparisons comprise VOLT, MedVAE, and MedITok. For these methods, the pretrained visual encoder remains frozen during downstream training. Within each task, we use the same data split, downstream architecture, optimizer, learning-rate schedule, batch size, and number of optimization steps. Published fully supervised segmentation results and complete vision-language systems are reported separately as contextual references; they are not part of the matched tokenizer comparison.

\noindent \textbf{Segmentation:}
For multi-class segmentation, we freeze the pretrained encoder and train a task-specific segmentation decoder/head. Training uses $8\times$A100 GPUs for {1000} steps with per-GPU batch size 4, AdamW, initial learning rate $1\times10^{-4}$, and cosine annealing scheduling. The same protocol is applied to \modelnamenb{}, MedITok, and MedVAE (with their respective frozen encoders) to isolate the effect of the learned representation.

\noindent \textbf{VQA and report generation (VLM fine-tuning):}
We use MedGemma-1.5 as the medical VLM and fine-tune it with PEFT using LoRA (rank $r{=}32$) for MedGemma. Across all visual encoders (our \modelnamenb{}, MedITok, and MedVAE), we keep the VLM architecture, LoRA configuration, and optimization settings fixed to attribute performance differences solely to the visual representation. We train on $3\times8$ A100 GPUs (24 GPUs total) with per-GPU batch size 4 and gradient accumulation 4 (effective batch size 384), using Adam with learning rate $1\!\times\!10^{-5}$ and a linear learning-rate schedule.\looseness-1

\noindent \textbf{Medical image synthesis:}
For medical image synthesis, we use the same compute and batching configuration as VQA/report generation. We optimize with Adam with learning rate $1\times10^{-5}$ with a linear schedule, keeping all other hyperparameters consistent across tokenizers to ensure fair comparison. We use \modelnamenb{} and other baseline as tokenized and dtokenized our 3D-Volumes for prior generative models like VicTr~\citep{susladkar2025victr}
, BTB3D~\citep{hamamci2025better} and MAGVITV2~\citep{yu2023language}

\noindent \textbf{Classification:}
To isolate the contribution of the tokenizer latent space, we adopt a linear-probing protocol for classification. Specifically, we freeze the entire pretrained encoder for all tokenizers and train only a lightweight MLP classification head on top of the fixed 16-dim per-volume embedding. This ensures that performance differences are attributable to the quality of the learned representations rather than differences in end-to-end fine-tuning capacity.

\begin{wraptable}{R}{0.52\textwidth}
\centering
\caption{\textbf{Inference cost per $256\times256\times32$ input window.} Memory is peak GPU allocation.}
\label{tab:inference_profiling}
\VOLTTableStyle
\begin{tabular*}{\linewidth}{@{\extracolsep{\fill}}lrrr@{}}
\toprule
\textbf{Method} & \shortstack{\textbf{Params.}\\\textbf{(M)}} & \shortstack{\textbf{Latency}\\\textbf{(ms)} $\downarrow$} & \shortstack{\textbf{Memory}\\\textbf{(GB)} $\downarrow$} \\
\midrule
VQ-VAE & 192 & 107 & 1.70 \\
MedVAE-3D & 307 & 113 & 1.89 \\
PUMIT-3D & 228 & 101 & 2.27 \\
MedITok-2D & 296 & 98 & 3.02 \\
\textbf{VOLT} & 254 & \textbf{92} & \textbf{1.64} \\
\bottomrule
\end{tabular*}
\end{wraptable}

\noindent \textbf{Inference-time volume processing:} \modelnamenb{} is fully volumetric and is not restricted to a fixed input volume size at inference. During inference, larger volumes are processed using a sliding-window strategy over the full volume, and window outputs are aggregated to reconstruct the full scan.

\textbf{{Inference Latency and Memory}}
\label{sec:inference_profiling}
{
We profile end-to-end reconstruction on $256 \times 256 \times 32$
input windows using the same hardware, numerical precision, and batch
size for all methods. Latency includes encoding and decoding, as well as
code assignment and code-to-latent reconstruction for discrete tokenizers.
For VOLT, this includes all ABSQ residual stages.
Table~\ref{tab:inference_profiling} reports the parameter count, latency
per window, and peak allocated GPU memory for each tokenizer.
}

\section{Extended Quantitative Comparison}

\subsection{Open-ended VQA Results}
\TableVQAOpenEnded
Table~\ref{tab:TableVQAOpenEnded} reports open-ended M3DVQA performance broken down by question type, revealing a consistent split between orientation style queries (Plane) and clinically grounded queries (Phase /\ Organ /\ Abnormality /\ Location). RadFM is substantially lower across metrics, reflecting weaker specialization for fine-grained 3D VQA. Among all, Med3DVLM attains the strongest Plane scores (BLEU 98.85, BERTScore 99.83), which is expected because plane identification has a small answer space and strong global cues, so an end-to-end model can tightly fit the dataset's canonical phrasing and nearly saturate token-overlap metrics. In contrast, \modelnamenb{} achieves the best overall mean (BLEU 54.52, ROUGE 58.75, METEOR 39.19, and BERTScore 93.57) and leads on clinically demanding categories, particularly Abnormality (BLEU 21.56 vs. MedVAE 19.95) and Location (BLEU 28.11 vs. MedVAE 26.19), where answers depend on semantically meaningful evidence and spatial grounding rather than global orientation alone. In such cases, \modelnamenb{} consistently improves over MediTok and MedVAE, indicating that its discrete representation exposes more reliable cues for both contrast-phase reasoning and localized pathology/anatomy description. Notably, \modelnamenb{} matches the “fully trained” systems while using a frozen visual backbone, suggesting the gains come from the quality and organization of the learned 3D representation rather than task-specific training.

\FloatBarrier
\section{Clinical Validation}
\label{supp:clinical_validation}

To assess clinical fidelity of \modelnamenb{} reconstructions, two radiologists independently evaluated 25 reconstructed 3D volumes spanning abdominal CT, abdominal MRI, chest CT, and brain scans by comparing \modelnamenb{} outputs against ground truth scans. Each reconstruction was scored as either acceptable or unacceptable based on its adherence to the anatomical and pathological coherence of the original image. The experts found 22 of the 25 cases (88\%) to be clinically acceptable, noting that the model produced anatomically coherent results with high-fidelity preservation of three-dimensional structures. Specifically, the model maintained strong through-plane consistency and realistic anatomical continuity across diverse regions, addressing a common limitation of existing 3D image generation approaches.\looseness-1

\section{Ablation Study}

\TableAblationSupp

Table~\ref{tab:TableAblationSupp} and Fig~\ref{fig:AblationGraphs} examine two factors that directly control the quality of \modelnamenb{} discrete volumetric representation: (i) which loss terms are necessary, and (ii) how much discrete capacity (codebook size) is required to reconstruct diverse 3D CT/MRI volumes faithfully.
\noindent \textbf{Ablation to show importance of loss functions:} As shown in Table~\ref{tab:TableAblationSupp}, removing $L_{ABSQ}$ causes the largest degradation, indicating that quantizer regularization is essential to keep token assignments stable and well-utilized; without it, the discrete bottleneck becomes noisy/collapsed and reconstruction quality drops. Removing both $L_{PCM}$ and $L{semantic}$ also yields a clear decline, showing that Stage-2 improvements are not coming from reconstruction alone. These terms actively organize the latent space to be consistent across patches and semantically grounded. When removed individually, dropping $L{PCM}$ hurts more than dropping $L{semantic}$, which is expected because PCM directly addresses the patch-wise drift problem that heavily affects perceptual consistency, while semantic alignment mainly refines the concept-level structure of features. Finally, removing the shuffle loss reduces performance as well, supporting the claim that Depth Shuffle provides supervision specifically tied to through-plane structure that pure reconstruction does not enforce.

\AblationGraphs

\noindent \textbf{Ablation on codebook size:} Fig.~\ref{fig:AblationGraphs} (a) shows the effect of varying the effective codebook size of ABSQ.  Reconstruction quality improves consistently with larger codebook capacity, with PSNR rising from 32.13 to 35.07, SSIM from 89.92 to 95.16, and LPIPS decreasing from 11.27 to 7.61, confirming that larger binary code spaces provide sufficient capacity to capture fine-grained anatomical detail.

\noindent \textbf{Ablation on number of BSQ blocks inside ABSQ:} Fig.~\ref{fig:AblationGraphs} (b) shows the effect of varying the number of BSQ blocks within ABSQ. Performance improves consistently as blocks increase from 2 to 8, with PSNR improving from 33.51 to 35.49, SSIM from 92.51 to 95.11, and LPIPS decreasing from 8.22 to 7.61. This validates the additive residual design; each additional BSQ block captures information missed by prior stages, progressively reducing quantization error and improving perceptual quality.

\SemanticAblation
\noindent\textbf{Ablation to validate semantic grounding from Stage-2 using report generation:}
To verify that Stage-2 actually improves the semantic quality of the learned
representation, we evaluate frozen Stage-1 and Stage-2 encoders on report
generation, a task that directly probes clinical language
grounding in the
latent representation quality. As shown in Table~\ref{tab:SemanticAblation},
Stage-2 consistently outperforms Stage-1 across all metrics
(BLEU 38.54 vs.\ 36.89, ROUGE 43.17 vs.\ 42.02, METEOR 40.12 vs.\ 38.75,
BERTScore 89.09 vs.\ 87.89), confirming that Stage-2's combined distillation and consistency objectives do indeed enrich the latent space with clinically meaningful semantics
beyond what volumetric pretraining alone provides. To isolate the contribution of semantic distillation, we additionally
evaluate a Stage-2 variant trained without $\mathcal{L}_{semantic}$.
Removing this objective degrades all metrics (BLEU 37.11, ROUGE 41.43,
BERTScore 86.92), falling below even Stage-1 on BERTScore, which indicates
that patch-consistency matching alone reshapes the latent geometry but does
not inject the clinical grounding needed for report generation; the
teacher distillation loss is essential for transferring scan-text
semantic structure into the scan-only encoder.

\noindent\textbf{Ablation to evaluate \modelnamenb{}’s Dependence on Teacher Features:} Although \modelnamenb{} is trained on a scan-only corpus, its Stage-2 semantic objective transfers clinical priors from a frozen teacher previously pretrained using paired scan-text data. Thus, \modelnamenb{} does not require reports paired with its 73,648 training volumes, but it does not eliminate scan-text supervision from the complete training lineage. To determine whether \modelnamenb{} merely inherits the teacher representation, we directly use the frozen visual features of HSENet-3D, CT-CLIP-3D, and
M3D-CLIP as latent representations and train the same reconstruction interface. As shown in Table~\ref{tab:TeacherAblationTable} (a), these representations produce substantially lower reconstruction and generation
quality than \modelnamenb{}. Although they contain clinically aligned semantics, the
teacher features are optimized primarily for cross-modal discrimination
rather than invertible volumetric compression. Moreover, M3D-CLIP produces
a 768-dimensional visual representation, whereas \modelnamenb{} uses a compact
16-dimensional latent representation. These results show that \modelnamenb{} does not
simply reuse the frozen teacher features; it incorporates transferred semantic structure into a compact latent space while preserving substantially more reconstructive information.

\noindent\textbf{Ablation on sensitivity of \modelnamenb{} to the choice of semantic teacher:} To evaluate whether the Stage-2 improvement depends specifically on M3D-CLIP, we replace it with HSENet-3D and CT-CLIP-3D while keeping the
\modelnamenb{} architecture, training corpus, objectives, reconstruction interface, and optimization protocol fixed. As shown in
Table~\ref{tab:TeacherAblationTable} (b), the benefit of semantic refinement generalizes across different teachers. HSENet-3D achieves the best PSNR and LPIPS, whereas M3D-CLIP obtains the best SSIM and r-FID. CT-CLIP-3D transfers less effectively, consistent with the mismatch between its CT-specific pretraining and our mixed CT/MRI training distribution. These results show that \modelnamenb{} is not tied to a particular semantic teacher, although teacher modality coverage influences the transferred representation.

\textbf{{Quantizer Comparison at Matched Bitrate}}
\label{sec:matched_quantizer_bitrate}
{
We compare quantizers using the same encoder--decoder architecture,
$256 \times 256 \times 32$ input crops, and a $16 \times 16 \times 2$
latent grid. For a quantizer with $S$ stages, the total bit budget per
latent position is $B = \sum_{s=1}^{S} b_s$, where $b_s$ is the number
of bits assigned to stage $s$. For RVQ, a stage with $K_s$ codebook
entries uses $b_s = \log_2 K_s$ bits. For the binary quantizers, $b_s$
is the number of binary dimensions. We fix $B=16$ for every method,
giving $2^{16}=65{,}536$ nominal code combinations per position and a
fixed-length payload rate of
\[
R_{\mathrm{fixed}}
= \frac{(16 \times 16 \times 2)\times 16}
       {256 \times 256 \times 32}
= 0.00390625 \ \text{bits per voxel}.
\]
\par
}

\begin{table}[t]
    \centering
    
    \caption{{\textbf{Quantizer ablation at a fixed bit budget.}
    All configurations use 16 total bits per latent position.}}
    \label{tab:matched_quantizer_bitrate}
    \VOLTTableStyle
\begin{tabular*}{\linewidth}{@{\extracolsep{\fill}}llrrrr@{}}
        \toprule
        \textbf{Quantizer} & \textbf{Configuration} &
        \textbf{Bits/pos.} &
        \textbf{PSNR} $\uparrow$ &
        \textbf{SSIM} $\times 100$ $\uparrow$ &
        \textbf{LPIPS} $\times 100$ $\downarrow$ \\
        \midrule
        BSQ          & 1 block, 16 binary dimensions & 16 & 23.11 & 71.10 & 10.32 \\
        LFQ          & 1 block, 16 binary dimensions & 16 & 22.41 & 70.17 & 11.47 \\
        RVQ          & 4 stages, 16 entries per stage & 16 & 21.41 & 69.15 & 9.32 \\
        Residual LFQ & 4 stages, 4 bits per stage & 16 & 25.08 & 84.20 & 9.88 \\
        \textbf{ABSQ} & 4 BSQ blocks, 4 bits per block & 16 &
        \textbf{26.67} & \textbf{86.90} & \textbf{8.09} \\
        \bottomrule
    \end{tabular*}
\end{table}

{
At the same stage count and bit allocation, ABSQ improves over residual
LFQ by $1.59$\,dB PSNR and $2.70$ points on the SSIM $\times 100$ scale
(Table~\ref{tab:matched_quantizer_bitrate}). ABSQ also reduces
LPIPS $\times 100$ by $1.23$ relative to RVQ, which has the lowest LPIPS
among the baselines.
\par
}

\TeacherAblation

\section{Additional Qualitative Analysis}\label{supp:additional_qual}

\TSNE
\textbf{Latent Space Analysis.}
To evaluate the robustness and anatomical organization of the learned latent space, we conduct an unsupervised t-SNE analysis on the validation set using encoder representations. For each 3D volume, we extract a 16-dimensional embedding and project it to 2D with identical t-SNE settings across all methods. As shown in Fig.~\ref{fig:TSNE}, where each color denotes a different anatomical region, \modelnamenb{} forms more compact and better-separated clusters with clearer inter-region margins compared to MedVAE and MedITok, which exhibit more dispersed and overlapping manifolds. This confirms \modelnamenb{} captures stronger region-specific structure and reduces anatomical ambiguity in its latent space.

\textbf{Latent Space Interpretability.}
To better assess whether \modelnamenb{} learns semantically meaningful representations, we perform a text-driven localization analysis using the \textbf{frozen} M3D-CLIP text encoder. Concretely, we encode organ prompts (e.g., \textit{``gallbladder''}, \textit{``right kidney''}, \textit{``liver''}, \textit{``stomach''}) into text embeddings, and extract the corresponding volume-level (and/or token-level) latent representations from \modelnamenb{}. We then compute a semantic matching score between the text embedding and the visual latent features, and backpropagate the score to the input volume to obtain a 3D Grad-CAM style relevance map (\ie{} gradients are aggregated over channels to produce a spatial importance volume, which is then visualized on representative slices).
\AttnMaps
As shown in Fig.~\ref{fig:AttnMaps}, the resulting attention maps consistently highlight the correct anatomical regions across multiple organs, producing sharper and more spatially coherent activations than diffuse responses. Notably, although \modelnamenb{} is trained in a scan-only regime (without paired text supervision), the text-conditioned gradients yield meaningful organ-localization maps, suggesting that \modelnamenb{} learns a latent geometry that is well aligned with the semantic manifold induced by M3D-CLIP. This qualitative evidence supports that our latent space preserves clinically relevant semantics and enables zero-shot text-to-region interpretability through simple similarity-based probing.

\textbf{3D VQA  (Open-ended).} Fig.~\ref{fig:OpenEndedVQA} presents examples that illustrate \modelnamenb{}'s ability to generate clinically grounded, reasoning-driven responses from frozen 3D representations. In the first case, \modelnamenb{} correctly identifies collateral ventilation as the core mechanism underlying left upper lobe hyperinflation, and further enriches the explanation by naming specific collateral pathways (Pores of Kohn, Canals of Lambert, Channels of Martin) and describing the check-valve effect during expiration, demonstrating depth beyond the ground truth. In the second case, \modelnamenb{} accurately diagnoses metastatic lymphadenopathy from a primary testicular germ-cell tumor, correctly explains the causal chain from retroperitoneal mass compression to ureteral displacement and obstructive hydronephrosis, and appropriately identifies the critical next clinical step. Across both examples, \modelnamenb{} produces internally consistent, anatomically grounded responses that align closely with ground truth in clinical reasoning and diagnostic conclusions. This shows that the learned 3D representations encode not just visual structure but semantically meaningful clinical context that supports complex medical question answering.

\OpenEndedVQA

We further observe a consistent refinement from \modelnamenb{}-StageI to \modelnamenb{}-StageII. While \modelnamenb{}-StageI produces relatively cluttered clusters with increased mixing between neighboring anatomical regions, \modelnamenb{}-StageII yields tighter intra-region groupings and sharper boundaries. This improvement indicates that our patch-level contrastive training encourages boundary-aware, region-consistent features by enforcing local semantic consistency, and that the semantic teacher--student distillation further regularizes the embedding geometry toward more discriminative and semantically aligned representations. In contrast, baseline tokenizers lack these constraints, leading to weaker anatomical separability and increased overlap in the projected space.

\textbf{Reconstruction Results.} Figs.~\ref{fig:AbdominalCTSupp}-\ref{fig:SpineCTSupp} present qualitative reconstruction comparisons across five anatomies and modalities; evaluated across all three anatomical planes (axial, coronal, sagittal). Across all cases, \modelnamenb{} reconstructions most closely match the ground truth in terms of tissue contrast, organ boundary sharpness, and structural coherence. In Abdominal-CT~(Fig. \ref{fig:AbdominalCTSupp}), \modelnamenb{} preserves fine vascular structures and organ interfaces in all three planes, while MedVAE shows mild intensity smoothing and MedITok introduces subtle boundary artifacts, particularly visible in coronal and sagittal views. In Brain-MRI (Fig. \ref{fig:BrainMRISupp}), \modelnamenb{} faithfully retains cortical folding patterns and white/grey matter contrast across all planes; MedITok notably loses fine sulcal detail in sagittal views. In Chest-MRI (Fig. \ref{fig:ChestCTSupp}), \modelnamenb{} maintains vessel sharpness and boundaries, while MedVAE and MedITok produce blurred reconstructions. In Pelvis-CT (Fig. \ref{fig:PelvisCTSupp} and Spine-CT (Fig. \ref{fig:SpineCTSupp}), \modelnamenb{} accurately reconstructs bony structures, joint spaces, and soft tissue boundaries, whereas others tend to over-smooth bone edges and show inconsistencies across planes. Overall, these multi-plane comparisons demonstrate that \modelnamenb{} produces volumetrically consistent reconstructions, not just in the primary axial plane but across all viewing orientations. This confirms that the learned discrete latent captures true 3D anatomical structure rather than slice-wise appearance.

\AbdominalCTSupp
\BrainMRISupp
\ChestCTSupp
\PelvisCTSupp
\SpineCTSupp

\section{Limitations and Future Work} \label{sec:lim}

While \modelnamenb{} achieves consistent improvements across  diverse downstream tasks, we identify several promising directions for further development. Our pretraining corpus spans 73,648 CT and MRI volumes with broad anatomical coverage; extending this to additional 3D modalities such as PET or 3D ultrasound is a natural next step that could further validate the generality of the proposed tokenization framework. Additionally, stage-2 semantic distillation leverages a frozen M3D-CLIP teacher to inject clinical semantics without requiring paired reports. As more stronger 3D vision-language model emerge, \modelnamenb{}'s distillation framework can incorporate them for richer semantic grounding.

\end{document}